\documentclass{article}
\usepackage[T1]{fontenc}

\usepackage{microtype}
\usepackage{graphicx}
\usepackage{stfloats}
\usepackage{needspace}
\usepackage{subcaption}
\usepackage{multirow}
\usepackage{multicol}
\usepackage[table]{xcolor}
\usepackage{tikz}
\usepackage{pifont}
\usepackage{fontawesome5}

\usepackage{hyperref}
\newcommand{\ours}{\mbox{OPSE}}

\let\AppendixAddContentsLine\addcontentsline

\usepackage[preprint]{icml2026}
\usepackage{amsmath}
\usepackage{amssymb}
\usepackage{xspace}
\usepackage{booktabs}
\usepackage{mathtools}
\usepackage{amsthm}
\usepackage{bbm}
\usepackage{dsfont}        
\usepackage{framed}        
\newenvironment{promptbox}{\setlength{\OuterFrameSep}{3pt}\setlength{\FrameSep}{4pt}\small\begin{framed}\ttfamily\frenchspacing\raggedright\setlength{\parindent}{0pt}\setlength{\parskip}{0pt}}{\end{framed}}

\usepackage[capitalize,noabbrev]{cleveref}

\theoremstyle{plain}
\newtheorem{theorem}{Theorem}[section]
\newtheorem{proposition}[theorem]{Proposition}

\theoremstyle{definition}

\theoremstyle{remark}

\usepackage{booktabs}
\usepackage{array}
\usepackage{tabularx}
\definecolor{gaingreen}{RGB}{34,139,34}

\newcolumntype{Y}{>{\centering\arraybackslash}X}
\usepackage[textsize=tiny]{todonotes}
\newcommand{\method}{\texttt{\ours}\xspace}
\newcommand{\cmark}{\ding{51}} 
\newcommand{\xmark}{\ding{55}} 

\icmltitlerunning{Zero-Data On-Policy Self-Evolution of Large Language Models}

\begin{document}

\twocolumn[
  \icmltitle{Zero-Data On-Policy Self-Evolution of Large Language Models}



  \icmlsetsymbol{equal}{*}

  \begin{icmlauthorlist}
    \newcommand{\authorsep}{\ificmlshowauthors\unskip\hspace{0.6em}\fi}
    \icmlauthor{Jiashuo Sun}{equal,uiuc}\authorsep
    \icmlauthor{Xueqiang Xu}{equal,uiuc}\authorsep
    \icmlauthor{Hao Zhang}{hkust}\authorsep
    \icmlauthor{Chengsong Huang}{stlouis}\authorsep
    \icmlauthor{Shaokun Zhang}{psu}\authorsep
    \icmlauthor{Yixuan Xie}{uiuc}\ificmlshowauthors\par\smallskip\fi
    \icmlauthor{Heng Wang}{uiuc}\authorsep
    \icmlauthor{Pengcheng Jiang}{uiuc}\authorsep
    \icmlauthor{Tao Feng}{uiuc}\authorsep
    \icmlauthor{Jiaxuan You}{uiuc}\authorsep
    \icmlauthor{Jiaxin Huang}{stlouis}\authorsep
    \icmlauthor{Shaowen Wang}{uiuc}\authorsep
    \icmlauthor{Jiawei Han}{uiuc}
  \end{icmlauthorlist}

  \icmlaffiliation{uiuc}{University of Illinois Urbana-Champaign}
  \icmlaffiliation{hkust}{The Hong Kong University of Science and Technology}
  \icmlaffiliation{stlouis}{Washington University in St. Louis}
  \icmlaffiliation{psu}{Pennsylvania State University}

  \icmlcorrespondingauthor{Jiawei Han}{hanj@illinois.edu}

  \icmlkeywords{Machine Learning, ICML}

  \vskip 0.3in
]



\printAffiliationsAndNotice{\textsuperscript{*}The first two authors contributed equally. Author order was chosen via quantum randomness.\space}

\begin{abstract}
On-policy self-distillation (OPSD) pairs each training problem with
privileged information that guides the teacher's predictions along the
student's own rollouts. How can a model learn to generate problem--hint
pairs that help it improve over successive rounds of self-distillation
without access to human-written training problems or reference answers?
We introduce On-Policy Self-Evolution (\method), a zero-data method that
trains the model as a synthesizer to design problems around strategies
it might overlook as a solver and to express each strategy in a hint
visible only to the teacher.
The synthesizer's GRPO reward scales with hint-induced teacher--student divergence only when the hint preserves the model's majority answer (the most frequent sampled answer) and increases its share of completed responses. Each training round distills the student
on generated problem--hint pairs with the lowest divergence early in
student responses. The updated student initializes the next round.
Across three model families and four competition math benchmarks,
one round improves average accuracy by 1.5--3.3 points, versus at most
0.7 for zero-data baselines and 0.3 for OPSD and GRPO on curated data.
Qwen3-4B rises from 55.7\% before training to 59.0\% after one round and 62.6\%
after three. \mbox{\href{https://github.com/GasolSun36/OPSE}{\faGithub\,\textsf{Code repository}}}.
\end{abstract}

\section{Introduction}
\label{sec:intro}

\begin{figure}[!t]
  \centering
  \includegraphics[width=\columnwidth]{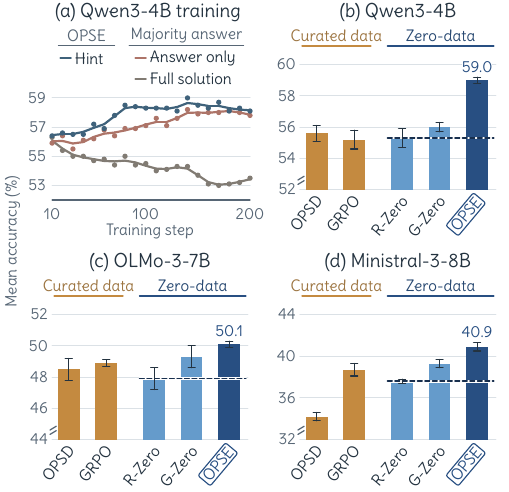}
  \caption{\textbf{Four-benchmark mean accuracy (\%).}
  (a) The teacher sees a hint (\method), the majority answer from 10 student responses, or one full response ending in that answer. Points show Qwen3-4B scores from Figure~\ref{fig:teacher_context_avg}. Lines show three-point smoothed trends.
  (b--d) OPSD and GRPO train on curated DeepMath problems. R-Zero, G-Zero, and \method (ours) generate their own training problems (Table~\ref{tab:main_math_results}, one round for \method). The dashed line in each panel marks the lowest mean accuracy among the three zero-data methods. Error bars show one standard deviation over three evaluation seeds.}
  \label{fig:intro_results}
\end{figure}

On-policy distillation (OPD) trains a student on responses it generates
itself, with a teacher supplying a next-token distribution at each step
\citep{agarwal2024gkd,gu2024minillm}. In on-policy self-distillation
(OPSD), the same model serves as both student and teacher. The student
sees only the problem, while the teacher also sees privileged information,
such as a reference solution \citep{pmlr-v306-zhao26be}. OPSD removes the need for a stronger teacher but asks more of the data: the teacher's entire advantage comes from the privileged information supplied for each problem.

\begin{figure*}[!t]
  \centering
  \includegraphics[trim=15bp 7bp 21bp 45bp,clip,width=0.96\textwidth]{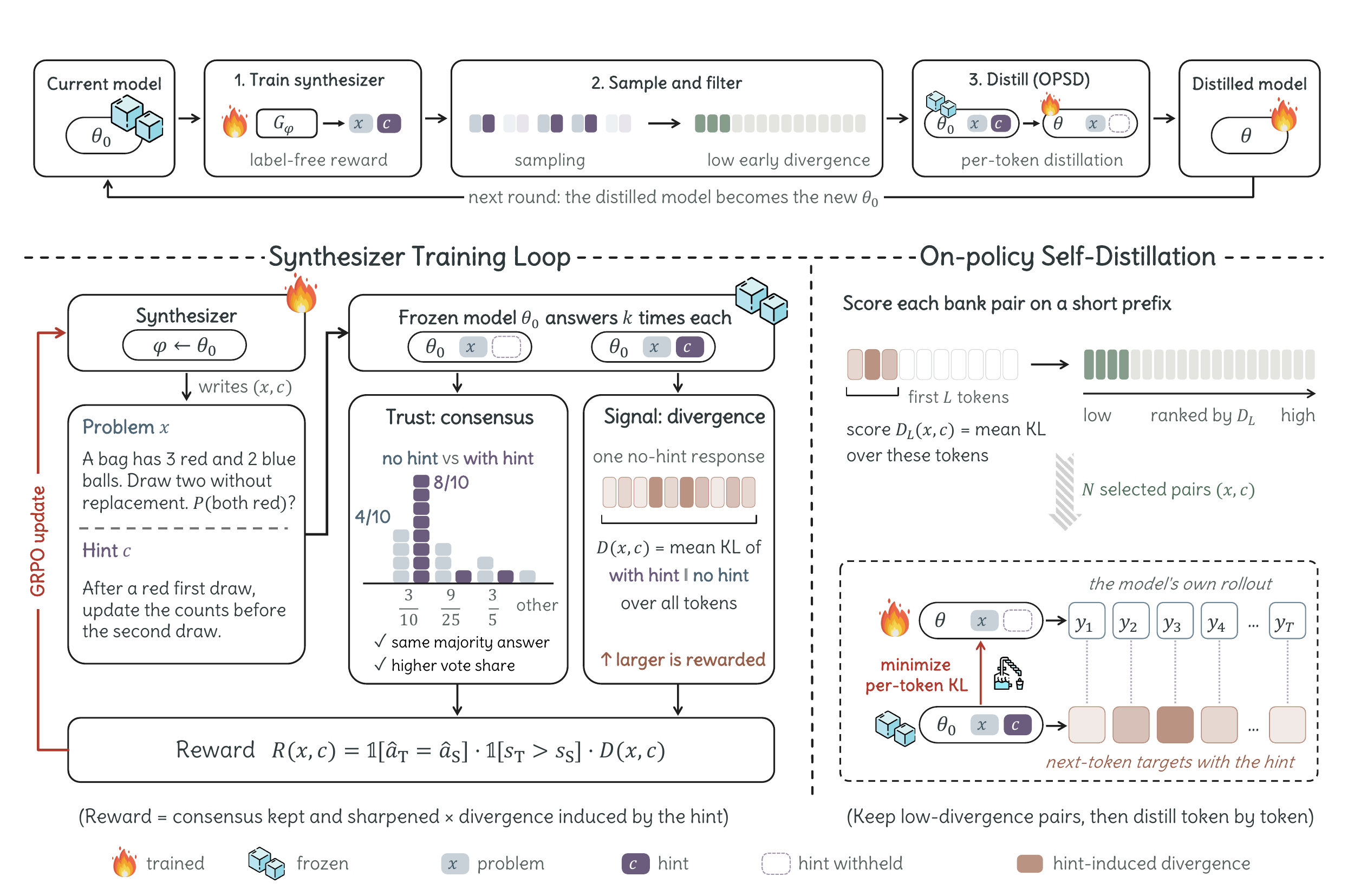}
  \caption{\textbf{One round of On-Policy Self-Evolution (\method).}
  \textbf{Top.} (1)~We train a synthesizer with GRPO. (2)~We sample problem--hint pairs from it, remove duplicates, and select pairs with low early divergence. (3)~We distill the student on the selected problems. The distilled student initializes the next round.
  \textbf{Lower left.} In the example, the hint raises the vote share of the same majority answer ($3/10$) from 4/10 to 8/10. When the hint preserves and strengthens consensus, a larger mean forward KL from hinted to unhinted next-token predictions over full unhinted responses earns a higher reward (full reward in Eq.~\eqref{eq:reward}).
  \textbf{Lower right.} From the synthesizer's own problem--hint pairs, we keep the $N$ with the lowest mean KL over the first $L$ tokens of unhinted responses. For each selected problem, the student generates a response and the frozen teacher uses the hint to supply its next-token targets.}
  \label{fig:main_method}
\end{figure*}

Constructing pairs of problems and privileged information for OPSD is
challenging, as each pair must satisfy two requirements. First, the
problem must elicit a learning signal.
In a problem that the student
already solves reliably, the output distributions of the teacher and the student nearly coincide regardless of the privileged information, and distillation does not provide a signal to learn from~\citep{sun2026asktodistill}. Second, changing the teacher's reasoning through privileged information is useful only if it leads to better guidance for the student. Reference solutions do not reliably serve this purpose. On
mathematical reasoning tasks, showing the teacher a full solution does not consistently improve the student~\citep{zhu2026manyfaces,kaur2026rethinking}. A hint about the strategy
can sometimes yield larger gains than the full derivation
\citep{tian2026selfteacher}, and how much of a worked solution to share
must be matched to what the student can learn \citep{yang2026capacity}.
A pair of problem and privileged information that provides a useful signal for one base model may provide none for another~\citep{qiu2026privilegedinformationdoesguarantee}, and a fixed curated dataset cannot adapt as the model improves.
We therefore study \textbf{zero-data self-evolution}, where a model generates its own training problems and supervision without human-written problems, reference solutions, or a stronger teacher. The central challenge is then the source of problem and privileged information: with no reference solutions and no stronger model,
what can the self-teacher know that the student does not?

Prior work has shown that a model can propose its own training
problems~\citep{zhao2025absolutezero,huang2025rzero}.
\textit{Our key observation is that writing a problem and solving it are
not symmetric: the synthesizer picks the key idea first and builds the problem
around it, whereas the solver must recover that idea from the statement
alone.}
For example, a model that designs an algebra problem around a substitution
can name it in a hint without revealing the answer. The hint can then guide
the teacher at the step where the student might miss the substitution.
G-Zero~\citep{huang2026gzero} uses such self-written hints
to construct preference pairs. 
Without a reference answer, we use the model's \textbf{majority answer},
the most frequent answer among its completed responses, as a proxy
for evaluating hints~\citep{wang2023selfconsistency,huang2023lmsi,zuo2025ttrl}.
R-Zero~\citep{huang2025rzero} uses this vote to reward responses that
match the majority answer. In OPSE, a hint can earn a reward for changing
the model's predictions only if it preserves the majority answer and
increases the fraction of completed responses that reach it. This check
measures whether the hint strengthens the model's existing consensus,
which can also form around an incorrect answer. The hint can also change
the relative probabilities of reasoning traces that reach the same answer.
When it does, the teacher's token-level predictions can convey a change
that final-answer reweighting cannot reproduce.

We introduce On-Policy Self-Evolution (\method), a zero-data framework
in which a model generates problems and hints for its own on-policy
self-distillation. A synthesizer
initialized from the model is trained with GRPO~\citep{shao2024deepseekmath}
to write a problem together with a hint. Along a response sampled from the
problem alone, a frozen copy of the model predicts the next token with and
without the hint. The difference between these predictions supplies the
distillation signal, and we measure its strength by the mean forward KL
divergence from the hinted to the unhinted distribution over the full
response. Optimizing this divergence alone would also reward a misleading
hint that produces a large shift by steering the model toward a different
answer. We therefore reward divergence only when the hint preserves the
model's majority answer and increases the fraction of samples that reach
it. For distillation, we sample and de-duplicate the synthesizer's outputs
and select the pairs with the lowest divergence over the first tokens of
student responses. This selection keeps problems on which the student's early reasoning
follows a path that the hinted teacher also supports, since disagreement
alone is a poor measure of what a student can learn
\citep{wang2026teachability}. The student trains on its own rollouts with the hint visible
only to the teacher, and the distilled student initializes the next round.
A frozen text-embedding model supports diversity during synthesis and
problem de-duplication.

Our contributions are threefold: (i)~We introduce \method, in which a
model writes problems and hints for its own on-policy self-distillation
without human-written problems, reference answers, or a stronger teacher.
(ii)~We develop a label-free reward for full-response divergence gated by
answer consensus, together with a selection rule based on early divergence.
(iii)~We validate \method on three model families and four
competition-level mathematics benchmarks. After one round, it improves
four-benchmark average accuracy (Figure~\ref{fig:intro_results}) by 3.3, 1.5, and 2.2 points on
Qwen3-4B-Instruct-2507, OLMo-3-7B-Instruct, and
Ministral-3-8B-Instruct-2512, whereas the zero-data baselines R-Zero and
G-Zero gain at most 0.7 points, and OPSD and GRPO trained on
DeepMath~\citep{he2025deepmath} with reference solutions and answers gain
at most 0.3. Three rounds raise the average accuracy of Qwen3-4B from 55.7\% to
62.6\%. Our contamination check finds no evidence of evaluation problem leakage during training
(Appendix~\ref{app:contamination}).

\section{Method}

\newcommand{\KL}{\mathrm{KL}}
\newcommand{\ind}{\mathds{1}}
\newcommand{\Top}{\operatorname{Top}}
\newcommand{\Lopsd}{\mathcal{L}_{\mathrm{OPSD}}}
\newcommand{\bank}{\mathcal{B}}
\newcommand{\Dtrain}{\mathcal{D}_{\mathrm{train}}}
\newcommand{\share}{\operatorname{share}}
\newcommand{\nov}{\operatorname{nov}}
\newcommand{\clip}{\operatorname{clip}}
\newcommand{\parse}{\operatorname{parse}}
\newcommand{\ans}{\operatorname{ans}}
\newcommand{\cl}{\operatorname{cl}}

Figure~\ref{fig:main_method} shows one round of \method. A single checkpoint
$\pi_{\theta_0}$ supplies the synthesizer, student, and frozen teacher, so
the model generates both the problems and the hints for its own distillation.
Training uses agreement among sampled answers without external labels.
The only auxiliary model is a text encoder used to identify duplicate
problems and encourage diversity. Appendix~\ref{app:implementation_details}
gives the pseudocode and hyperparameters.

\subsection{Preliminaries}
\label{sec:formulation}

\paragraph{Student and teacher.}
Given a problem $x$ and a hint $c$, the \emph{student} sees only the problem and the \emph{teacher} additionally sees the hint.
Let $u_S(x)$ be the student prompt, i.e., the problem followed by an instruction to reason step by step and to put the final answer in \texttt{\textbackslash boxed\{\}}, and let $u_T(x,c)$ be the teacher prompt, which states the problem, presents the hint as a reference solution, and ends with the same instruction (Appendix~\ref{app:prompts}).
We write
\begin{equation}
\begin{aligned}
\pi_\theta(\cdot\mid x) &\coloneqq \pi_\theta\big(\cdot\mid u_S(x)\big),\\
\pi_{\theta_0}(\cdot\mid x,c) &\coloneqq \pi_{\theta_0}\big(\cdot\mid u_T(x,c)\big)
\end{aligned}
\label{eq:roles}
\end{equation}
for the student and the teacher.
The student is initialized at $\theta_0$ and trained.
The teacher is a frozen copy of $\theta_0$, so its targets do not drift with the student during a round.

\paragraph{Hint-induced divergence.}
The synthesizer reward and the data selection both measure how strongly the hinted context changes the model's next-token predictions along a student response.
For a response $y$ to $x$ and a position $t$, let
\begin{equation}
p^S_t=\pi_{\theta_0}(\cdot\mid x,y_{<t}),
\qquad
p^T_t=\pi_{\theta_0}(\cdot\mid x,c,y_{<t})
\label{eq:pst}
\end{equation}
be the predictions of the same model under the student and the teacher prompt.
We compute the forward KL $\KL(p^T_t\,\|\,p^S_t)$, in which the teacher's distribution weights the log-ratio, on the union of the two top-$m$ sets, $U_t=\Top_m(p^S_t)\cup\Top_m(p^T_t)$:
\begin{equation}
\begin{aligned}
\delta_t
  &= \KL\big(\tilde p^T_t \,\big\|\, \tilde p^S_t\big) \\
  &= \sum_{v\in U_t} \tilde p^T_t(v)\,\log\frac{\tilde p^T_t(v)}{\tilde p^S_t(v)},
\end{aligned}
\label{eq:delta}
\end{equation}
where $\tilde p$ is $p$ restricted to $U_t$ and renormalized, $\tilde p(v)=p(v)/\sum_{u\in U_t}p(u)$.
The divergence of a response over its first $n$ positions is
\begin{equation}
\bar\delta_n(x,c;y)=\frac{1}{n}\sum_{t=1}^{n}\delta_t .
\label{eq:delta_bar}
\end{equation}
Because both distributions come from the same frozen model, $\delta_t$ measures only the effect of the teacher's context, i.e., the hint together with its reference-solution framing.
It has the same direction as the distillation loss (\S\ref{sec:distill}); the two differ in their support, and the loss also clips each term.

Evaluating a synthesizer by its student's downstream accuracy would require labeled problems and a full distillation run for each candidate. We train it with the label-free reward below (bilevel objective in Appendix~\ref{app:synth_training}).

\subsection{Synthesizer and Reward}
\label{sec:reward}

\paragraph{Synthesizer.}
We initialize $G_\phi$ from $\pi_{\theta_0}$ and sample problem--hint
pairs $(x,c)$ using a fixed instruction $I$. It asks for a self-contained
problem with a single answer and a hint that helps a tutor guide the
student without revealing that answer (Appendix~\ref{app:prompts}).

\paragraph{Answer statistics.}
For a valid pair, the frozen model draws $k$ student responses $y_1,\dots,y_k\sim\pi_{\theta_0}(\cdot\mid x)$ and $k$ teacher responses $y'_1,\dots,y'_k\sim\pi_{\theta_0}(\cdot\mid x,c)$.
Let $\ans(y)$ denote the final answer extracted from a completed response and $\equiv$ denote symbolic equivalence.
For a candidate answer $a$ we count
\begin{equation}
\begin{aligned}
c_S(a)&=\textstyle\sum_{i=1}^{k}\ind\big[\ans(y_i)\equiv a\big],\\
c_T(a)&=\textstyle\sum_{j=1}^{k}\ind\big[\ans(y'_j)\equiv a\big],
\end{aligned}
\label{eq:counts}
\end{equation}
and let $n_S$ and $n_T$ be the numbers of student and teacher responses that finish.
For each context, the \emph{majority answer} is an answer with the highest count, even if its share is below 50\%. Its \emph{vote share} is the fraction of completed responses that give that answer:
\begin{equation}
\begin{aligned}
\hat a_S &\in \arg\max_a c_S(a), & s_S &= \frac{c_S(\hat a_S)}{n_S},\\
\hat a_T &\in \arg\max_a c_T(a), & s_T &= \frac{c_T(\hat a_T)}{n_T},
\end{aligned}
\label{eq:majority}
\end{equation}
where ties for $\hat a_T$ favor the answer with the largest $c_S$.

\paragraph{Answer gates.}
Two gates compare the majority answers and their vote shares.
\begin{align}
g_{\mathrm{cons}} &= \ind\big[c_S(\hat a_S)\ge 2\big]\cdot\ind\big[s_T > s_S\big], \label{eq:gates}\\
g_{\mathrm{same}} &= \ind\big[c_S(\hat a_T) = c_S(\hat a_S) \ge 1\big]. \notag
\end{align}
The \emph{consensus-strengthening} gate requires the hint to raise the vote share, $s_T>s_S$, and requires at least two student answers to agree, which excludes cases where every sampled student answer is distinct.
The \emph{consensus-preserving} gate holds when the teacher's majority answer is also a majority answer of the student, i.e., $\hat a_T\equiv\hat a_S$ up to ties.
The hint may thus strengthen the model's consensus, but may not change the majority answer; the intent is to avoid rewarding hints that pull the model toward answers it does not already support.

\paragraph{Signal strength.}
Among pairs that pass the gates, we reward hints that change the model's predictions strongly, on the premise that these carry more signal to distill.
Let $\mathcal{Y}$ be the first $k_D$ student responses that finish and have at least $n_0$ tokens.
The strength of the pair is the hint-induced divergence over these full responses, averaged per response:
\begin{equation}
D(x,c) = \frac{1}{|\mathcal{Y}|}\sum_{y\in\mathcal{Y}} \bar\delta_{|y|}(x,c;y).
\label{eq:div}
\end{equation}
This term gives little reward to trivial problems and to hints that leave the model's predictions unchanged.

\paragraph{Reward.}
The two gates determine whether the hint earns reward for the divergence
it induces,
\begin{equation}
R_{\mathrm{core}}(x,c)=g_{\mathrm{cons}}\,g_{\mathrm{same}}\,D(x,c).
\label{eq:reward_core}
\end{equation}
Appendix~\ref{app:synth_training} gives the full reward, including the
validity and completion gates and the diversity penalties. We update
the synthesizer with GRPO~\citep{shao2024deepseekmath}, keeping
$\pi_{\theta_0}$ frozen. The answer gates apply only during synthesizer training.

\subsection{Problem Bank}
\label{sec:bank}

After training, we sample $N_{\mathrm{gen}}$ generations from the synthesizer and retain the pairs that pass the validity check in Eq.~\eqref{eq:valid}.
We remove semantic and lexical near-duplicates and filter malformed problems and hints. The bank $\bank$ contains problem--hint pairs without reference answers (Appendix~\ref{app:bank_selection}).

\subsection{Distillation-Time Selection}
\label{sec:filter}

For each pair in the bank, we sample $k_{\mathrm{sel}}$ student responses $\tilde y_1,\dots,\tilde y_{k_{\mathrm{sel}}}\sim\pi_{\theta_0}(\cdot\mid x)$ but generate only their first $L$ tokens, and keep the prefixes with at least two tokens:
\begin{equation}
\mathcal{E}=\big\{\tilde y_{j,\le L}\ :\ 1\le j\le k_{\mathrm{sel}},\ \big|\tilde y_{j,\le L}\big|\ge 2\big\},
\label{eq:prefixes}
\end{equation}
where $\tilde y_{j,\le L}$ denotes the first $\min(L,|\tilde y_j|)$ tokens of $\tilde y_j$.
We score the pair by the mean hint-induced divergence on these prefixes,
\begin{equation}
D_L(x,c) = \frac{1}{|\mathcal{E}|}\sum_{y\in\mathcal{E}} \bar\delta_{|y|}(x,c;y),
\label{eq:prefix_div}
\end{equation}
and keep the $N$ pairs with the smallest scores as the training set,
\begin{equation}
\Dtrain=\arg\min_{\mathcal{S}\subseteq\bank,\ |\mathcal{S}|=N}\ \sum_{(x,c)\in\mathcal{S}} D_L(x,c).
\label{eq:select}
\end{equation}

The two stages favor opposite ends of the same divergence.
The synthesizer is rewarded for a large divergence over full responses, which favors hints that change the model's predictions substantially.
A large divergence, however, does not guarantee useful supervision when the hint itself may be flawed: a hint can shift the teacher's predictions, for example by introducing assumptions that are absent from the problem, without helping the student derive the answer from the problem alone.
Selection therefore keeps, among the resulting pairs, those on which the hinted teacher stays closest to the student along the student's own responses; Figure~\ref{fig:filter_ablation} compares this rule with high-divergence and random selection.
Scoring only the first $L$ tokens of each response retains most of the benefit of scoring full responses, while bounding the cost of selecting the training pairs.

\subsection{On-Policy Self-Distillation}
\label{sec:distill}

We initialize the student $\pi_\theta$ at $\theta_0$ and train it on $\Dtrain$ with on-policy self-distillation (OPSD)~\citep{pmlr-v306-zhao26be}.
For each problem, the student samples $n_d$ responses $y\sim\pi_\theta(\cdot\mid x)$, and the frozen teacher $\pi_{\theta_0}(\cdot\mid x,c)$ scores the same tokens by teacher forcing.
Let $\ell_t(\theta)$ denote a clipped surrogate of the forward KL from the hinted teacher to the student at token $t$, computed on the teacher's top-$K$ tokens and the remaining probability mass. As in the official OPSD implementation, clipping each term from above can make the resulting loss $\ell_t$ negative (Appendix~\ref{app:distill_loss}).

We minimize
\begin{equation}
\Lopsd(\theta) = \mathbb{E}_{x\sim\Dtrain}\,\mathbb{E}_{y\sim\pi_\theta(\cdot\mid x)}
\Big[\frac{1}{|y|}\sum_{t=1}^{|y|}\ell_t(\theta)\Big]
\label{eq:cd}
\end{equation}
for $S_{\mathrm{opsd}}$ optimizer steps, with gradients flowing only through the student; the teacher distribution is a fixed target.
Without reference answers for the synthetic problems, the objective has no reward term.
The supervision is dense, a target distribution at every token instead of one pseudo-label per problem, and it is computed on the student's own samples.
Final-answer reweighting preserves the relative odds of responses with the
same answer. A hint can change those odds
(\hyperref[prop:answer_reweight]{Proposition~\ref*{prop:answer_reweight}}).

\paragraph{Iterating rounds.}
Let $\theta^{(r)}$ be the student checkpoint of round $r$ with the highest validation accuracy (AMC23; Appendix~\ref{sec:eval_protocol}), with $\theta^{(0)}$ the initial model.
Round $r+1$ starts from
\begin{equation}
\theta_0^{(r+1)}=\theta^{(r)},
\qquad
G_\phi^{(r+1)}\leftarrow\pi_{\theta^{(r)}},
\label{eq:rounds}
\end{equation}
so the distilled student initializes the synthesizer and serves as the frozen model for rewards, selection, and distillation.

\section{Experiments}
\subsection{Experimental Setup}
\label{sec:experimental_setup}

\begin{table*}[!t]
\centering
\caption{\textbf{Performance on math reasoning benchmarks across three models.}
Zero-Data denotes methods that do not use external data during
post-training (\cmark: yes; \xmark: no).
Benchmark scores show mean average@16 accuracy (\%) over three evaluation seeds, with standard deviations in parentheses.
Avg.\ is the arithmetic mean across the four benchmarks. For each run, we report the checkpoint with the highest AMC23 accuracy; AIME24, AIME25, and HMMT25 are held-out test benchmarks, and Avg.\ also includes AMC23, which is used for checkpoint selection. Bold scores mark the highest accuracy on each benchmark and on Avg. within each model group.}
\label{tab:main_math_results}
\small
\setlength{\tabcolsep}{5pt}
\renewcommand{\arraystretch}{1.08}
\definecolor{oursrow}{HTML}{E5EEFC}
\newcommand{\resultscore}[2]{#1\,{\normalfont\scriptsize\color{black!65}(#2)}}
\newcommand{\resultdash}{\noalign{\hbox to \linewidth{%
  \color{black!55}\xleaders\hbox{\rule{3pt}{0.45pt}\kern2.5pt}\hfill}}}
\newcommand{\modelcell}[3]{%
  \multirow{6}{*}{\shortstack[c]{%
    #1\\[2pt]%
    #2\\#3}}}
\begin{tabularx}{\textwidth}{clc*{5}{>{\centering\arraybackslash}X}}
\toprule
\textbf{Model} & \textbf{Method} & \textbf{Zero-Data}
& \textbf{AMC23} & \textbf{AIME24} & \textbf{AIME25}
& \textbf{HMMT25} & \textbf{Avg.} \\
\midrule

\modelcell{\includegraphics[height=13pt]{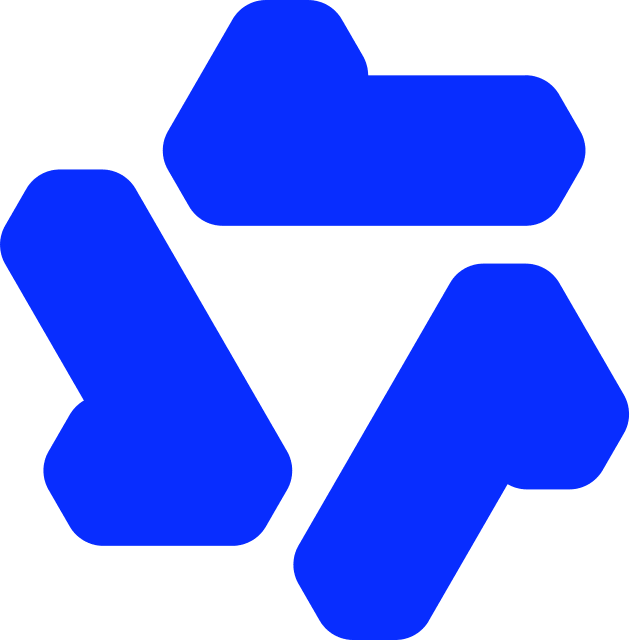}}{Qwen3-4B-}{Instruct-2507}
& Base & \cmark & \resultscore{85.6}{0.5} & \resultscore{61.4}{0.5} & \resultscore{47.1}{1.7} & \resultscore{28.9}{0.2} & \resultscore{55.7}{0.4} \\
& OPSD & \xmark & \resultscore{84.8}{0.1} & \resultscore{62.4}{1.4} & \resultscore{45.6}{1.5} & \resultscore{29.5}{0.8} & \resultscore{55.6}{0.5} \\
& GRPO & \xmark & \resultscore{84.4}{0.8} & \resultscore{61.7}{0.5} & \resultscore{45.6}{1.8} & \resultscore{29.1}{1.7} & \resultscore{55.2}{0.6} \\
& R-Zero & \cmark & \resultscore{84.7}{0.3} & \resultscore{61.2}{1.1} & \resultscore{46.3}{1.0} & \resultscore{29.1}{0.4} & \resultscore{55.3}{0.6} \\
& G-Zero & \cmark & \resultscore{85.1}{0.7} & \resultscore{62.6}{1.1} & \resultscore{47.1}{0.2} & \resultscore{29.2}{0.2} & \resultscore{56.0}{0.3} \\
\resultdash
\rowcolor{oursrow}
& \textbf{\ours} & \cmark & \resultscore{\textbf{88.3}}{0.8} & \resultscore{\textbf{64.8}}{1.2} & \resultscore{\textbf{51.2}}{0.8} & \resultscore{\textbf{31.6}}{0.4} & \resultscore{\textbf{59.0}}{0.2} \\
\midrule

\modelcell{\includegraphics[height=13pt]{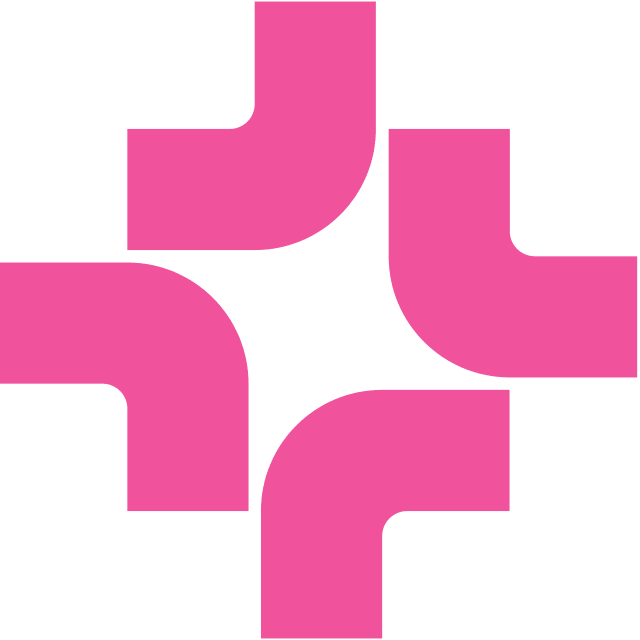}}{OLMo-3-7B-}{Instruct}
& Base & \cmark & \resultscore{80.5}{0.3} & \resultscore{52.8}{1.2} & \resultscore{37.8}{0.2} & \resultscore{23.3}{0.4} & \resultscore{48.6}{0.4} \\
& OPSD & \xmark & \resultscore{80.5}{0.4} & \resultscore{52.8}{1.3} & \resultscore{38.3}{1.8} & \resultscore{22.4}{0.5} & \resultscore{48.5}{0.7} \\
& GRPO & \xmark & \resultscore{80.9}{1.1} & \resultscore{52.6}{0.4} & \resultscore{38.6}{0.8} & \resultscore{23.5}{0.5} & \resultscore{48.9}{0.2} \\
& R-Zero & \cmark & \resultscore{80.3}{0.8} & \resultscore{51.5}{0.6} & \resultscore{37.5}{0.9} & \resultscore{22.3}{0.9} & \resultscore{47.9}{0.7} \\
& G-Zero & \cmark & \resultscore{80.3}{1.2} & \resultscore{52.9}{1.2} & \resultscore{39.2}{0.6} & \resultscore{\textbf{24.7}}{0.7} & \resultscore{49.3}{0.7} \\
\resultdash
\rowcolor{oursrow}
& \textbf{\ours} & \cmark & \resultscore{\textbf{82.1}}{0.3} & \resultscore{\textbf{53.1}}{0.9} & \resultscore{\textbf{40.9}}{0.6} & \resultscore{24.2}{0.9} & \resultscore{\textbf{50.1}}{0.2} \\
\midrule

\modelcell{\includegraphics[height=13pt]{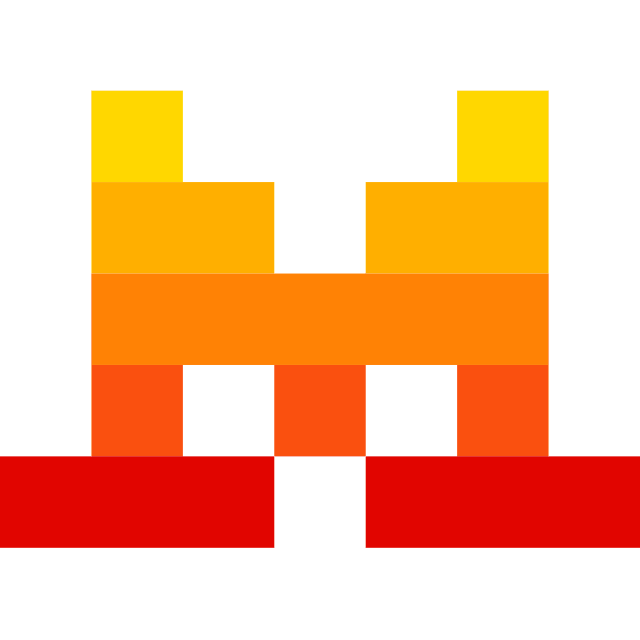}}{Ministral-3-8B-}{Instruct-2512}
& Base & \cmark & \resultscore{71.9}{0.5} & \resultscore{37.8}{0.6} & \resultscore{28.1}{0.6} & \resultscore{17.2}{0.4} & \resultscore{38.7}{0.1} \\
& OPSD & \xmark & \resultscore{62.2}{0.6} & \resultscore{33.3}{0.8} & \resultscore{27.4}{1.6} & \resultscore{13.8}{0.4} & \resultscore{34.2}{0.4} \\
& GRPO & \xmark & \resultscore{\textbf{72.0}}{1.1} & \resultscore{38.3}{1.3} & \resultscore{27.8}{0.8} & \resultscore{16.7}{0.9} & \resultscore{38.7}{0.6} \\
& R-Zero & \cmark & \resultscore{70.7}{0.3} & \resultscore{37.2}{0.5} & \resultscore{26.9}{0.3} & \resultscore{15.7}{0.5} & \resultscore{37.6}{0.2} \\
& G-Zero & \cmark & \resultscore{70.8}{0.3} & \resultscore{39.9}{0.3} & \resultscore{29.2}{1.5} & \resultscore{17.4}{0.3} & \resultscore{39.3}{0.4} \\
\resultdash
\rowcolor{oursrow}
& \textbf{\ours} & \cmark & \resultscore{71.4}{0.3} & \resultscore{\textbf{42.6}}{0.3} & \resultscore{\textbf{31.3}}{1.3} & \resultscore{\textbf{18.2}}{0.8} & \resultscore{\textbf{40.9}}{0.4} \\
\bottomrule
\end{tabularx}
\end{table*}

\subsubsection*{Models \& Datasets}
We evaluate Qwen3-4B-Instruct-2507, OLMo-3-7B-Instruct, and
Ministral-3-8B-Instruct-2512.
Our evaluation covers AMC23
\citep{aimo2024amc}, AIME24 \citep{h4aime24}, AIME25
\citep{mathaiaime25}, and HMMT25 \citep{hmmt2025feb}.

\subsubsection*{Baselines}
We report each starting checkpoint as \textbf{Base}. The zero-data baselines,
\textbf{R-Zero} \citep{huang2025rzero} and \textbf{G-Zero}
\citep{huang2026gzero}, generate their own training problems. On
DeepMath-103K \citep{he2025deepmath}, \textbf{OPSD} \citep{pmlr-v306-zhao26be}
uses reference solutions and answers as teacher context, while \textbf{GRPO}
\citep{shao2024deepseekmath} uses reference answers to score rollouts.
Appendix~\ref{sec:baseline_reproduction} gives the training procedure used to reproduce each of these four baselines.

\subsubsection*{Implementation Details}
For each model, one round of \method uses 30 GRPO steps for the
synthesizer and 200 OPSD steps for the student, with eight student
rollouts per problem. From about 8,000 generated pairs, we retain the
20\% (about 1,600) with the lowest mean forward KL over the first 512
tokens of student responses. The answer gates apply only during
synthesizer training. Appendix~\ref{app:implementation_details} gives
the full training settings.

We evaluate checkpoints every 10 training steps (every 20 for the OPSD
and GRPO baselines). Table~\ref{tab:main_math_results} reports each
method's checkpoint with the highest AMC23 accuracy. AIME24, AIME25,
and HMMT25 are held out for testing. Following \citet{li2025start}, we
report average@16 over three seeds. For each seed, we average the
fraction of correct responses among 16 samples per problem across
problems. Appendix~\ref{sec:eval_protocol} gives the evaluation protocol.
We found no duplicated evaluation problems among the selected training
problems under the checks in Appendix~\ref{app:contamination}.

\subsection{Main Results}
According to Table~\ref{tab:main_math_results}, one round of \method improves four-benchmark mean accuracy over the starting checkpoint by 3.3, 1.5, and 2.2 percentage points on Qwen3-4B, OLMo-3-7B, and Ministral-3-8B, respectively. The largest gain for any baseline is 0.7 points.
\method improves on the starting checkpoint on all three held-out benchmarks for every model. The two largest gains are on AIME24 for Ministral-3-8B (+4.8 points) and AIME25 for Qwen3-4B (+4.1).
On HMMT25 for OLMo-3-7B, G-Zero leads \method by 0.5 points. On AMC23, the checkpoint-selection benchmark, \method scores 0.5 points below the starting checkpoint for Ministral-3-8B.

Among the zero-data baselines, R-Zero rewards agreement with the model's majority answer. Its four-benchmark mean falls below the starting checkpoint by 0.4, 0.7, and 1.1 points on Qwen3-4B, OLMo-3-7B, and Ministral-3-8B, respectively. G-Zero uses self-written hints without checking whether they preserve the majority answer and gains 0.3--0.7 points.
The ordering is consistent with the design of \method, which uses agreement on the majority answer to assess hints and uses the hinted teacher's next-token predictions to train the student.

On DeepMath, OPSD uses the same distillation update as \method. Its four-benchmark mean accuracy changes by $-0.1$, $-0.1$, and $-4.5$ percentage points from the starting checkpoints on Qwen3-4B, OLMo-3-7B, and Ministral-3-8B, respectively. GRPO stays within 0.5 points of each starting checkpoint (Table~\ref{tab:main_math_results}). 
Figure~\ref{fig:teacher_context_avg} isolates the choice of teacher context on Qwen3-4B. At step 200, mean accuracy is 58.1\% with a generated hint and 53.5\% with a full student solution ending in the majority answer.

\subsection{Further Analysis}
We examine the behavior of \method and the contribution of each individual
component to its performance. Appendix~\ref{app:compute_efficiency} compares training compute and accuracy on Qwen3-4B.

\subsubsection*{Iterative Self-Evolution}
\begin{figure}[!htb]
  \centering
  \includegraphics[width=\linewidth]{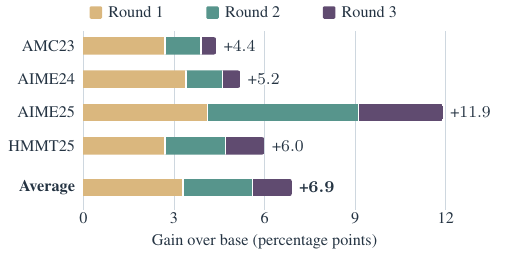}
  \caption{\textbf{Accuracy gains across three rounds of \ours{} on Qwen3-4B-Instruct-2507.}
    Each segment gives the gain in average@16 accuracy over the preceding checkpoint. Bar-end labels give the total gain over Base. Average weights all four benchmarks equally, including AMC23, used for checkpoint selection.
    \hyperref[fig:iterative_training_benchmarks]{Figure~\ref*{fig:iterative_training_benchmarks}} in the appendix shows the full results.}
  \label{fig:iterative_training_average}
\end{figure}

We test whether accuracy improves further in a new round, where the updated student initializes the
synthesizer and serves as the frozen teacher. Starting from Qwen3-4B,
four-benchmark mean accuracy rises from 55.7\% to 59.0\%, 61.3\%, and
62.6\% after rounds one, two, and three, respectively
(Figure~\ref{fig:iterative_training_average}). Each round adds less than
the one before, with gains of 3.3, 2.3, and 1.3 percentage points.
The later rounds help most on the two benchmarks with the lowest starting
accuracies. Together, rounds two and three add 7.8 points on AIME25 and
3.3 on HMMT25, compared with 1.7 on AMC23 and 1.8 on AIME24. Mean
accuracy across the three held-out benchmarks rises from 45.8\% before
training to 53.5\% after round three.

\begin{table}[!ht]
    \centering
    \footnotesize
    \setlength{\tabcolsep}{1.5pt}
    \caption{\textbf{Reward ablation results on Qwen3-4B-Instruct-2507.} Avg.\ also includes AMC23, which is used for checkpoint selection. Best results in each column
    are highlighted in bold.}
    \label{tab:reward_ablation}
    \renewcommand{\arraystretch}{1.23}
    \begin{tabular*}{\columnwidth}{@{\hspace{2pt}\extracolsep{\fill}}l@{\hspace{5pt}}ccccc@{\hspace{2pt}}}
        \toprule
        Setting & \shortstack{AMC\\2023} & \shortstack{AIME\\2024} & \shortstack{AIME\\2025} & \shortstack{HMMT\\2025} & Avg. \\
        \midrule
        Base & 85.6 & 61.4 & 47.1 & 28.9 & 55.7 \\
        \ours
        & \textbf{88.3} & \textbf{64.8} & \textbf{51.2}
        & \textbf{31.6} & \textbf{59.0} \\
        No synthesizer training
        & 87.7 & 62.7 & 49.7 & 30.5 & 57.6 \\
        No strengthening gate
        & 87.0 & 64.6 & 50.6 & 30.6 & 58.2 \\
        No KL reward
        & 86.8 & 64.4 & 49.9 & 29.6 & 57.7 \\
        No preservation gate
        & 88.0 & 63.5 & 50.7 & 31.0 & 58.3 \\
        \bottomrule
    \end{tabular*}
\end{table}

\begin{figure}[!t]
    \centering
    \includegraphics[width=0.9\linewidth]
    {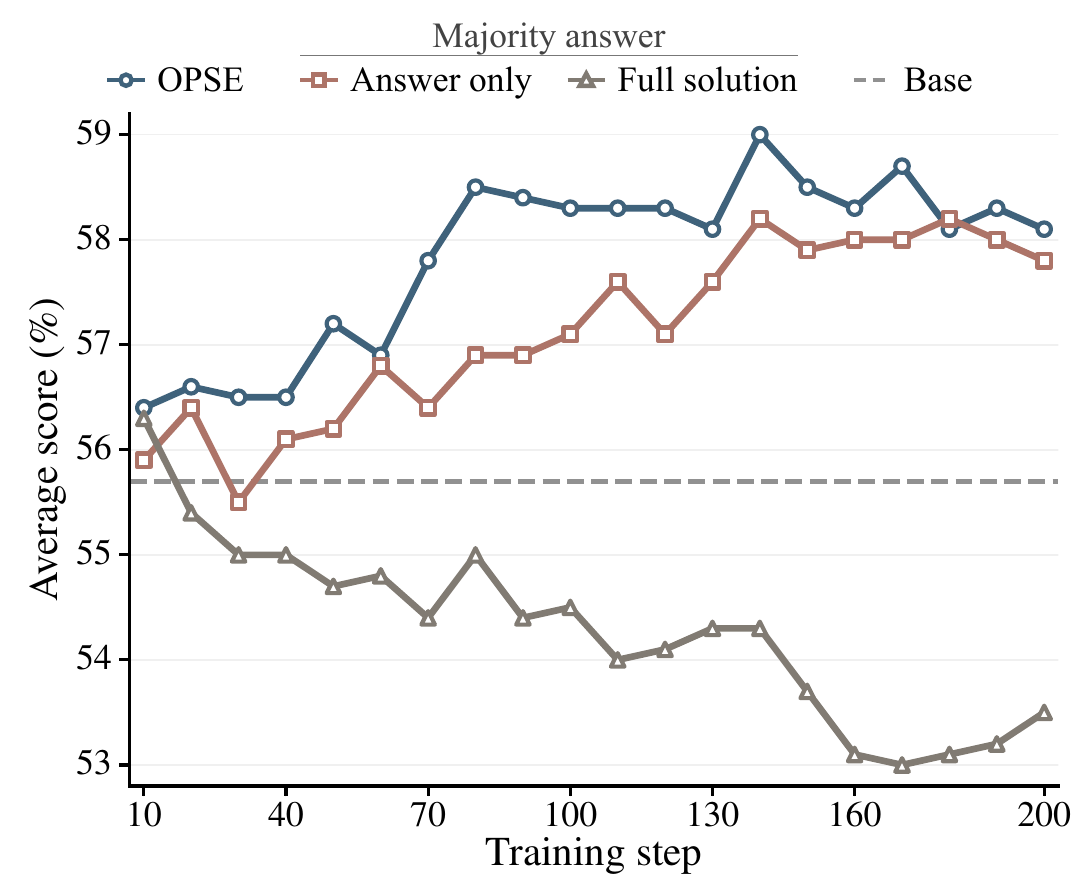}
    \caption{\textbf{Effect of privileged information on OPSD training.}
    Curves show four-benchmark mean accuracy. \method gives the teacher a generated hint. The other two runs use the majority answer from 10 student responses, supplied alone or with the full reasoning from one response ending in that answer.
    The dashed line marks the base model's accuracy.}
    \label{fig:teacher_context_avg}
\end{figure}

\subsubsection*{Effect of the Synthesizer Reward}
As Table~\ref{tab:reward_ablation} shows, four-benchmark mean accuracy
on Qwen3-4B rises from 55.7\% to 57.6\% when we leave the synthesizer at
its initial weights and apply the same selection and distillation steps
to the problem--hint pairs it generates. This 1.9-point gain exceeds that
of every Qwen3-4B baseline in Table~\ref{tab:main_math_results}, where
G-Zero achieves the largest gain at 0.3 points.
This result is consistent with the asymmetry between writing and solving
a problem. The synthesizer can build a problem around a key idea that
the student must recover from the problem alone. Training the synthesizer
with the full reward adds another 1.4 points, bringing mean accuracy to 59.0\%.

Removing the KL reward term produces the largest drop among the reward
ablations. Mean accuracy falls to 57.7\%, close to the 57.6\% obtained
without synthesizer training. Removing the consensus-strengthening gate
lowers mean accuracy by 0.8 points to 58.2\%, and removing the
consensus-preserving gate lowers it by 0.7 points to 58.3\%. The full
reward achieves the highest accuracy on all four benchmarks. 
The reward also ties the synthesizer to the current student.
At the start of each new round, we compute the reward using a frozen copy of the updated student.
The synthesizer thus receives feedback on how its hints change the predictions of that checkpoint.

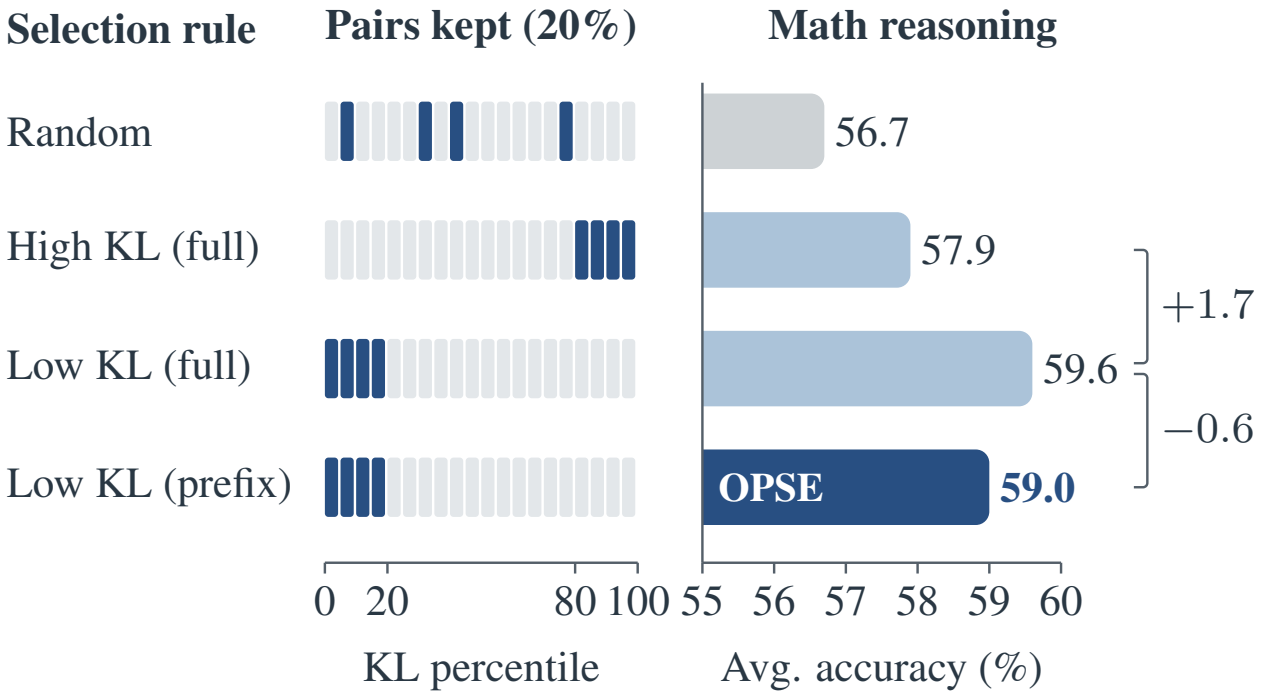
\begin{figure}[!t]
  \centering
  \resizebox{\linewidth}{!}{%
  \begin{tikzpicture}[x=1bp,y=1bp,inner sep=0pt,outer sep=0pt,
      font=\fontsize{8}{9}\selectfont,text=figFiveInk]
    \definecolor{figFiveInk}{HTML}{293743}
    \definecolor{figFiveBlue}{HTML}{284F82}
    \definecolor{figFiveLight}{HTML}{ABC3D9}
    \definecolor{figFiveEmpty}{HTML}{E3E7EA}
    \definecolor{figFiveGray}{HTML}{CDD2D5}
    \tikzset{axis/.style={draw=figFiveInk!80,line width=.45bp},
      heading/.style={font=\fontsize{8}{9}\selectfont\bfseries}}

    \node[heading,anchor=west] at (0,123) {Selection rule};
    \node[heading] at (88,123) {Pairs kept (20\%)};
    \node[heading] at (168,123) {Math reasoning};

    \foreach \row/\yy/\rulelabel/\score/\barcolor in {
        0/104/Random/56.7/figFiveGray,1/82/High KL (full)/57.9/figFiveLight,
        2/60/Low KL (full)/59.6/figFiveLight,3/38/Low KL (prefix)/59.0/figFiveBlue}{
      \foreach \bin in {0,...,19}{
        \pgfmathtruncatemacro{\keep}{
          (\row==0 && (\bin==1 || \bin==6 || \bin==8 || \bin==15)) ||
          (\row==1 && \bin>=16) || (\row>=2 && \bin<4)}
        \ifnum\keep=1 \def\bincolor{figFiveBlue}\else \def\bincolor{figFiveEmpty}\fi
        \fill[\bincolor,rounded corners=.65bp]
          ({59+2.9*\bin},\yy-5.5) rectangle ++(2.45,11);
      }
      \node[anchor=west] at (0,\yy) {\rulelabel};
      \pgfmathsetmacro{\endx}{129+13.3*(\score-55)}
      \begin{scope}
        \clip (129,\yy-8) rectangle (\endx+1,\yy+8);
        \fill[\barcolor,rounded corners=2.5bp] (125,\yy-7) rectangle (\endx,\yy+7);
      \end{scope}
      \ifnum\row=3
        \node[anchor=west,text=white,font=\bfseries\fontsize{7.5}{8}\selectfont]
          at (132,\yy) {OPSE};
        \node[anchor=west,text=figFiveBlue] at (\endx+2,\yy) {\bfseries\score};
      \else
        \node[anchor=west] at (\endx+2,\yy) {\score};
      \fi
    }
    \draw[axis] (129,24) -- (129,113);
    \draw[axis] (59,24) -- (117,24);
    \foreach \p in {0,20,80,100}{
      \draw[axis] ({59+.58*\p},24) -- ++(0,-2);
      \node at ({59+.58*\p},17) {\p};
    }
    \draw[axis] (129,24) -- (195.5,24);
    \foreach \v in {55,...,60}{
      \draw[axis] ({129+13.3*(\v-55)},24) -- ++(0,-2);
      \node at ({129+13.3*(\v-55)},17) {\v};
    }
    \node at (88,4) {KL percentile};
    \node at (162.25,4) {Avg. accuracy (\%)};
    \foreach \top/\bottom/\delta in {82/61/{+1.7},59/38/{-0.6}}{
      \draw[axis,rounded corners=.8bp] (209,\top) -- (211.5,\top)
        -- (211.5,\bottom) -- (209,\bottom);
      \node[anchor=west] at (214,{(\top+\bottom)/2}) {$\delta$};
    }
  \end{tikzpicture}}
  \caption{\textbf{Effect of KL-based data selection.}
  Each rule retains 20\% of the pairs. High and low refer to mean forward KL over the full response or its first 512 tokens (prefix). Accuracy averages four benchmarks at the checkpoint selected on AMC23.}
  \label{fig:filter_ablation}
\end{figure}

\subsubsection*{Data Selection}
Once a pair passes the answer gates, the synthesizer earns more reward
for a hint that induces a larger divergence, all else equal. Should
selection also favor high-divergence pairs? Figure~\ref{fig:filter_ablation}
compares four ways to keep 20\% of the bank. When we rank pairs by mean
forward KL over full student responses, training on the lowest-KL pairs
yields 59.6\% four-benchmark mean accuracy, compared with 57.9\% for the
highest-KL pairs and 56.7\% for a random sample. Both ends of the ranking
outperform random selection, and the low end is 1.7 points above the high end.

\begin{figure*}[!t]
  \centering
  \begin{tikzpicture}[x=.01\textwidth,y=1mm,
      every node/.style={font=\scriptsize,inner sep=0pt,outer sep=0pt}]
    \newcommand{\mainplots}[1]{\includegraphics[#1]{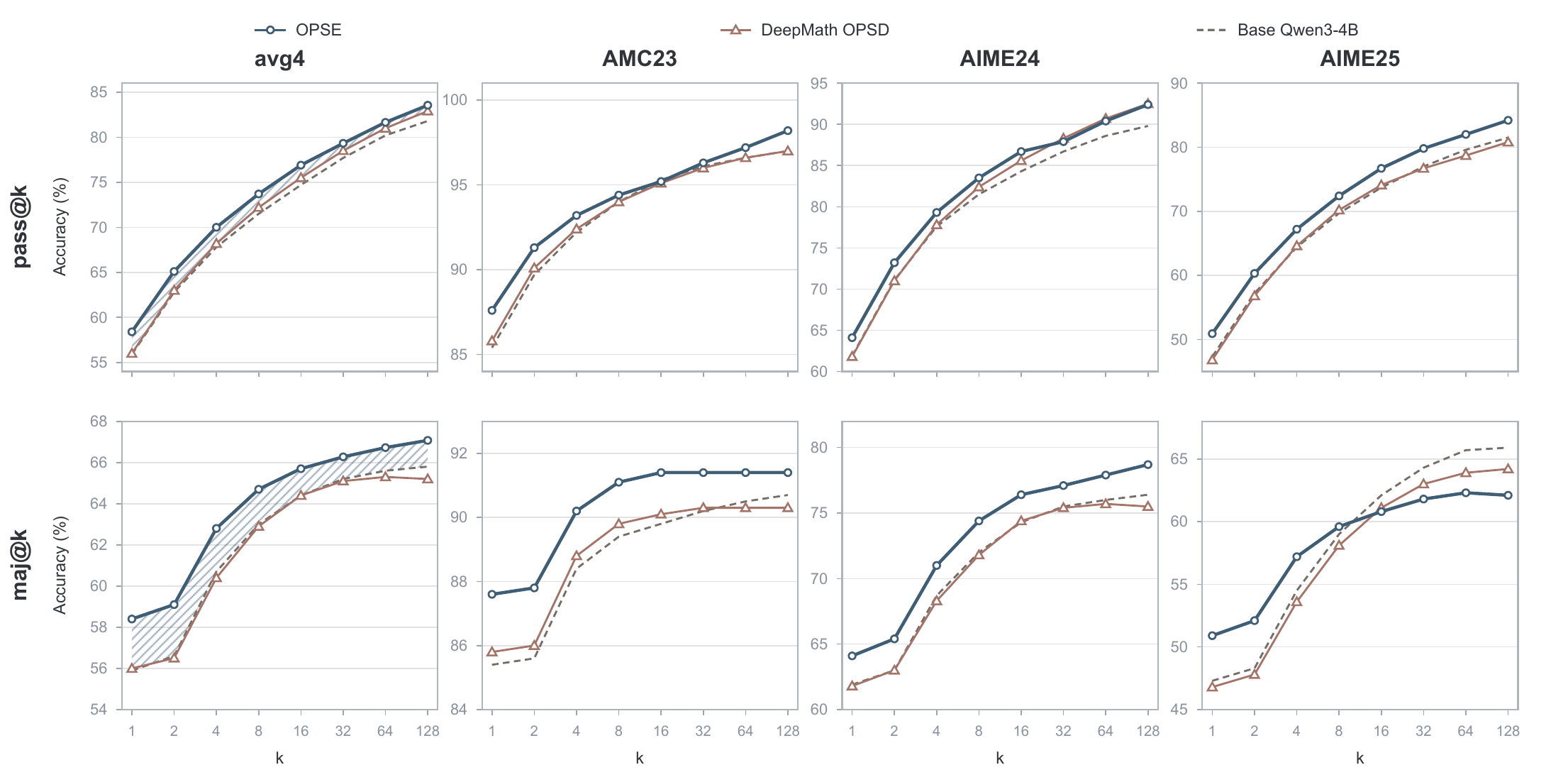}}
    \newcommand{\hmmtplots}[1]{\includegraphics[#1]{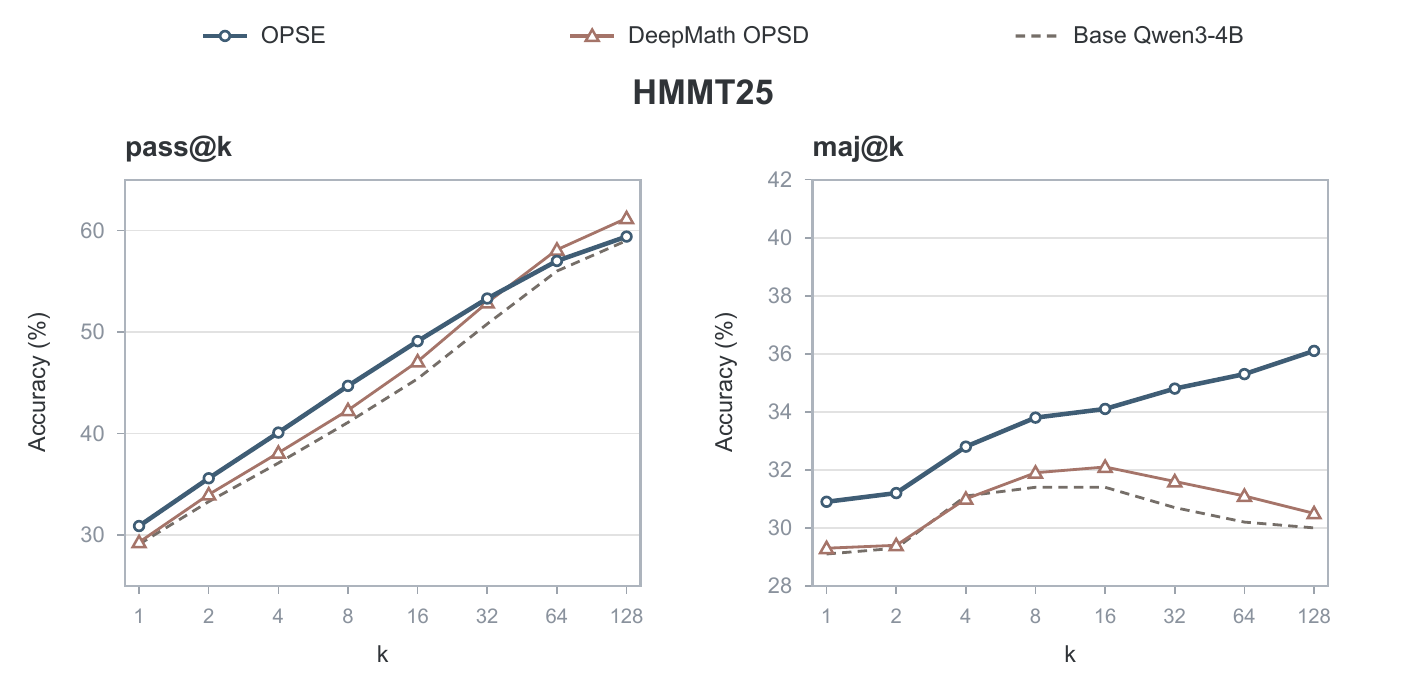}}
    \newcommand{\curvepanel}[5]{%
      \edef\paneloptions{viewport=#2,clip,width=.166\noexpand\textwidth,height=21mm}
      \node[anchor=south west] at (0,0)
        {\expandafter#1\expandafter{\paneloptions}};
      \edef\ticklist{#5}
      \foreach \tick in \ticklist{
        \node[anchor=east] at (-.65,{21*(\tick-#3)/(#4-#3)}) {\tick};
      }
    }
    \newcommand{\budgetticks}[1]{%
      \foreach \idx/\budget in {0/1,2/4,4/16,6/64,7/128}{
        \pgfmathsetmacro{\tickx}{16.6*(9+\idx*(#1-18)/7)/#1}
        \draw[gray] (\tickx,0) -- (\tickx,-.65);
        \node[anchor=north] at (\tickx,-1.1) {\budget};
      }
    }
    \foreach \x/\title in {6/Avg.,25.2/AMC23,44.4/AIME24,63.6/AIME25,82.8/HMMT25}{
      \node[font=\footnotesize\bfseries] at ({\x+8.3},53) {\title};
    }
    \node[rotate=90] at (.6,39.5) {pass@$k$ (\%)};
    \node[rotate=90] at (.6,10.5) {maj@$k$ (\%)};
    \foreach \x/\xlow/\xhigh/\pmin/\pmax/\pticks/\mmin/\mmax/\mticks in {
      6/82.1/296.65/54/86/{55,65,75,85}/54/68/{54,60,66},
      25.2/325.85/540.4/84/101/{85,90,95,100}/84/93/{84,88,92},
      44.4/569.6/784.15/60/95/{60,70,80,90}/60/82/{60,70,80},
      63.6/813.35/1027.9/45/90/{50,60,70,80,90}/45/68/{45,55,65}}{
      \begin{scope}[shift={(\x,29)}]
        \edef\viewbox{\xlow\space 277.3 \xhigh\space 473.12}
        \curvepanel{\mainplots}{\viewbox}{\pmin}{\pmax}{\pticks}
      \end{scope}
      \begin{scope}[shift={(\x,0)}]
        \edef\viewbox{\xlow\space 48.55 \xhigh\space 244.37}
        \curvepanel{\mainplots}{\viewbox}{\mmin}{\mmax}{\mticks}
        \budgetticks{285}
      \end{scope}
    }
    \begin{scope}[shift={(82.8,29)}]
      \curvepanel{\hmmtplots}{59.6 48.35 307.9 244.15}{25}{65}{30,40,50,60}
    \end{scope}
    \begin{scope}[shift={(82.8,0)}]
      \curvepanel{\hmmtplots}{389.6 48.35 637.9 244.15}{28}{42}{28,32,36,40}
      \budgetticks{330}
    \end{scope}
    \node at (51,-6.7) {Samples per problem ($k$)};
    \definecolor{curveblue}{RGB}{63,93,117}
    \definecolor{curvered}{RGB}{178,111,98}
    \definecolor{curvegrey}{RGB}{121,111,103}
    \draw[curveblue,thick] (22,58.5) -- (25,58.5);
    \draw[curveblue,fill=white] (23.5,58.5) circle[radius=1.2pt];
    \node[anchor=west] at (26,58.5) {\ours};
    \draw[curvered,thick] (39,58.5) -- (42,58.5);
    \draw[curvered,fill=white] (40.5,59.1) -- (40.12,58) -- (40.88,58) -- cycle;
    \node[anchor=west] at (43,58.5) {DeepMath OPSD};
    \draw[curvegrey,dashed,thick] (65,58.5) -- (68,58.5);
    \node[anchor=west] at (69,58.5) {Base Qwen3-4B};
  \end{tikzpicture}
  \caption{\textbf{On Qwen3-4B, \ours{} leads both baselines in pass@$k$ and maj@$k$ on all four benchmarks at $k=1,2,4,8$.}
  With majority voting, \ours{} reaches 64.7\% mean accuracy with eight samples, exceeding both baselines at sixteen (64.4\% each).
  Rows show pass@$k$ and maj@$k$ on a logarithmic sampling axis. The first column averages the four benchmarks equally, including the checkpoint-selection benchmark AMC23.
  Hatching marks the gap to the strongest baseline at each budget. Vertical scales vary by panel.
  We use 256 samples per problem at the checkpoints in Table~\ref{tab:main_math_results}, so pass@$1$ can differ slightly from the average@16 reported there.}
  \label{fig:passk-majk-main}
\end{figure*}
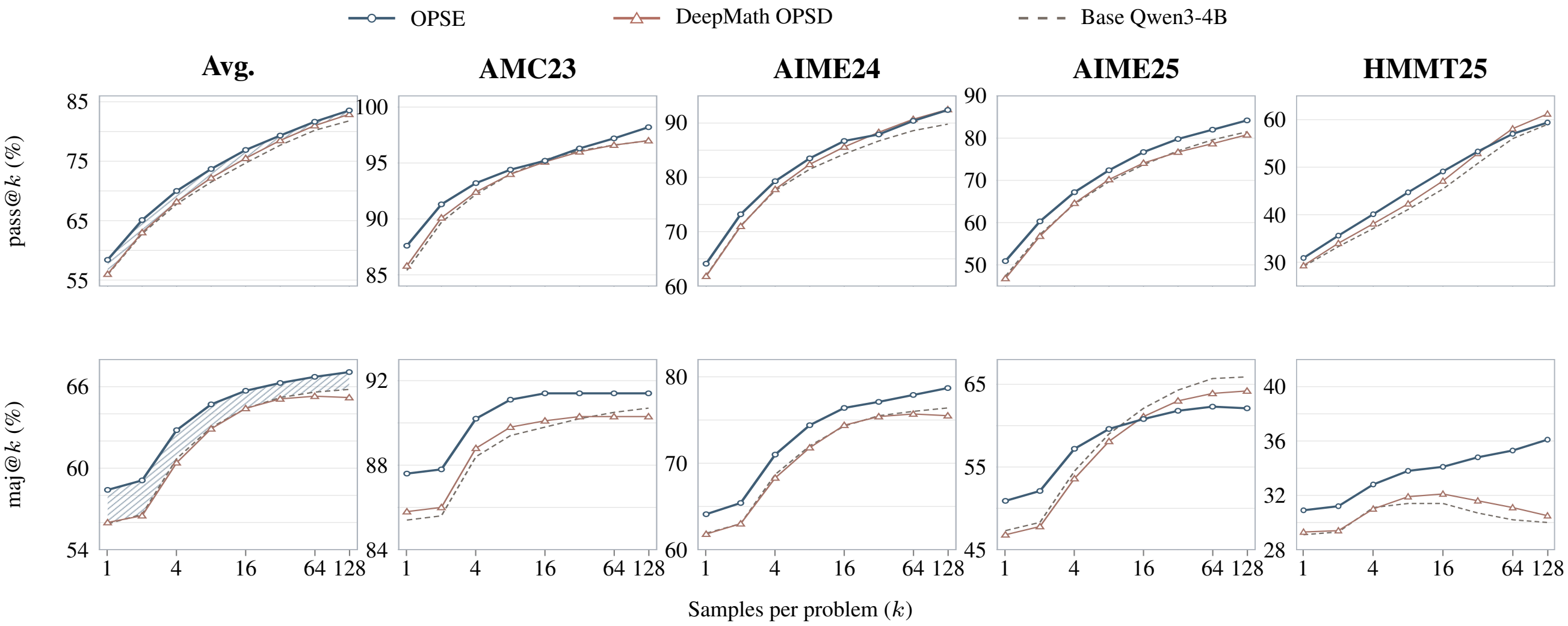

Rewarding a large divergence and then selecting a small one are not at
odds, because the two stages act at different levels.
The reward shapes the bank by changing which pairs the synthesizer learns
to generate. As Table~\ref{tab:reward_ablation} shows, removing the KL
reward term lowers mean accuracy from 59.0\% to 57.7\% under the same
selection rule. Selection then acts on individual pairs. We do not
reapply the answer gates to pairs sampled for the bank, so a large
divergence can also arise when a hint misleads the teacher, for example
by introducing an assumption absent from the problem. Keeping the
lowest-KL pairs is a conservative choice among these unchecked pairs.
G-Zero uses a related rule, retaining pairs in the lower half of its
Hint-$\delta$ scores for preference training \citep{huang2026gzero}.
Scoring only the first 512 tokens of each student response yields 59.0\%,
2.3 points above random selection and 0.6 below full-response scoring.
We use this prefix rule because it reduces the number of tokens we
generate and score during selection.

\subsubsection*{Choice of Privileged Information}
We keep the same 1,600 selected problems and vary only what the teacher sees
alongside each problem. We give it the synthesizer's hint, the majority
answer from 10 student responses, or a full student solution ending in
that answer. All three contexts are generated without external labels.
Figure~\ref{fig:teacher_context_avg} shows the clearest effect for the
full solution. Four-benchmark mean accuracy falls from 55.7\% before
training to 55.4\% at step 20 and reaches 53.5\% at step 200. By then,
accuracy is below its starting value on every benchmark, as
Appendix~\ref{sec:context_dynamics_per_bench} shows. The other two contexts
both help. At step 140, both runs reach their peak mean accuracy,
59.0\% with the hint and 58.2\% with the answer alone. The hint leads at
19 of 20 checkpoints and reaches 58.5\% by step 80.

One possible explanation is that a full solution commits the teacher to
one route. If the student takes another, the teacher may favor a step
whose prerequisites the student has yet to establish. This is consistent
with the drop on Ministral-3-8B when DeepMath OPSD uses DeepSeek-R1
solutions in Table~\ref{tab:main_math_results}. A final answer leaves the
route open, and a hint can give the teacher an idea to apply to the
student's partial solution.

\subsubsection*{Probing the Reasoning Capability Boundary}
\citet{yue2025boundary} use pass@$k$ at large $k$ to probe which problems
a model can solve given many attempts. We ask how much \method changes
this coverage and how much it improves reliability with few attempts.
Figure~\ref{fig:passk-majk-main} compares the Qwen3-4B base model with
\method and DeepMath OPSD trained from that checkpoint. We draw 256 samples
per problem and compute both metrics as described in Appendix~\ref{sec:eval_protocol}.

\textbf{Finding a correct solution (pass@$k$).}
\method leads both baselines on every benchmark at $k=1,2,4,8$. Its
four-benchmark mean lead over DeepMath OPSD is 2.4 percentage points
with one attempt and 2.1 with two, falling below one point at $k=128$.
Across the four benchmarks, mean pass@256 is 83.6\% for \method
and 82.7\% for the base model. The narrowing lead over DeepMath OPSD through $k=128$
suggests that training helps most when only a few attempts are available.

\textbf{Selecting the correct answer by vote (maj@$k$).}
With majority voting \citep{wang2023selfconsistency}, \method leads both
baselines on every benchmark at $k=1,2,4,8$. With eight samples per
problem, it reaches 64.7\% mean voting accuracy, slightly above the
64.4\% that either baseline reaches with twice as many samples.
At $k=128$ on HMMT25, \method samples a correct answer slightly less
often than DeepMath OPSD (59.4\% vs.\ 61.2\%), yet wins the vote more
often (36.1\% vs.\ 30.5\%). Among sample sets containing a correct
answer, the vote therefore selects a correct answer about 61\% of the
time for \method, compared with 50\% for DeepMath OPSD.
On AIME25, both baselines overtake \method in voting accuracy at $k=16$.
With 128 samples, \method finds a correct answer on more problems than
the base model (84.2\% vs.\ 81.5\%), but the vote selects one on fewer
(62.1\% vs.\ 65.9\%). A correct answer thus appears but loses the vote
on 22.1\% of AIME25 problems for \method, compared with 15.6\% for the
base model.

\section{Related Work}
\label{sec:related}

\subsection{On-Policy Self-Distillation}
In OPD, a teacher scores each token of the student's own rollouts
\citep{agarwal2024gkd,gu2024minillm}. In context distillation, a model
learns to reproduce outputs generated with extra instructions or a scratchpad
after that context is removed
\citep{snell2022context}. OPSD combines these ideas: a frozen copy with
access to a reference solution supervises the student's rollouts
\citep{pmlr-v306-zhao26be}. SDPO conditions the current policy on runtime errors
or a successful rollout for the same problem \citep{hubotter2026sdpo}.
Teacher context can include a full solution or its abstraction
\citep{tian2026selfteacher} or a partial solution matched, along with the
supervised tokens, to the student's capacity \citep{yang2026capacity}.
E$^2$-OPSD \citep{liu2026e2opsd} gives the teacher a similar problem retrieved
along with its solution and uses the student--teacher entropy
gap to set each token's update direction and strength. OPSD can degrade thinking
models \citep{kaur2026rethinking}. With a separate teacher, OPD variants
add forward KL at high-entropy teacher tokens \citep{jin2026eopd} or
restrict the loss to tokens with learnable disagreement
\citep{wang2026teachability}.

Another line of work studies the data that OPD needs. A single training
example recovers most of the gain of full-data OPD \citep{fu2026oneexample},
eight hard examples match training on the full DAPO-Math-17k
\citep{hou2026matters}, and problems generated by the teacher can stand in
for real ones \citep{li2026datafree}. Ask-to-Distill \citep{sun2026asktodistill}
trains a synthesizer, initialized from the student, to write problems on
which a frozen student--teacher pair yields useful supervision. In all these methods, the teacher's advantage comes from outside the model: a separate teacher, human-written context, curated
reference solutions, or verified feedback. In \method, the model writes both
the problems and the privileged information itself, and sampled answer agreement determines which hints earn the synthesizer a reward.

\subsection{Zero-Data Self-Evolution}
Self-evolution methods train a model on its own outputs to reduce the need
for human supervision. Many still start from human data: STaR keeps
self-generated rationales that reach the ground-truth answer
\citep{zelikman2022star}, Self-Instruct grows a small seed set of
human-written tasks \citep{wang2023selfinstruct}, Self-Rewarding Language
Models judge their own responses after fine-tuning on seed data
\citep{yuan2024selfrewarding}, and SPIN trains a model to distinguish
human-annotated responses from its own \citep{chen2024spin}. Without labels,
a common signal is the model's majority answer
\citep{wang2023selfconsistency}. \citet{huang2023lmsi} fine-tune a model on
sampled rationales that reach its majority answer on unlabeled problems, and TTRL
\citep{zuo2025ttrl} uses agreement with the majority answer as a reinforcement learning reward
on unlabeled test problems.

Zero-data methods also let the model write its own problems. Absolute Zero
\citep{zhao2025absolutezero} has one model propose and solve code reasoning
tasks that a code executor verifies. R-Zero \citep{huang2025rzero} co-evolves a
Challenger, which proposes problems near the limit of a Solver's ability,
with the Solver, which is trained toward its own majority answers.
G-Zero \citep{huang2026gzero} targets open-ended generation: a Proposer writes
queries and hints and is rewarded by how much a hint changes the Generator's
token-level predictions on its own unassisted response, and the Generator is
trained with DPO to internalize the hint-guided improvement. Training toward the majority answer, as in TTRL and
R-Zero, rewards answers that the model already reaches. Even with
ground-truth verifiable rewards, \citet{yue2025boundary} find that the gains
of reinforcement learning stay within the reasoning boundary of the base
model, as measured by pass@$k$ at large $k$, whereas distillation from a
stronger teacher can extend it. \method uses the vote only in the
synthesizer's reward, which favors hints that preserve the majority answer and increase its vote share, and
trains the student on its own rollouts using the next-token predictions supplied by the hint-conditioned teacher
at each step.

\section{Conclusion}
\label{sec:conclusion}

In \method, a model writes problems and hints for on-policy self-distillation
without curated data, labels, or an external teacher. The GRPO synthesizer
withholds the answer and earns a reward proportional to hint-induced
divergence only when the hint preserves and strengthens consensus.
Distilling on pairs with the lowest early divergence raises four-benchmark
average accuracy by 1.5--3.3 points in one round across three model families,
outperforming zero-data baselines and OPSD and GRPO on curated data.
Three rounds raise Qwen3-4B from 55.7\% to 62.6\%.
The reward requires final answers that can be checked for
agreement. Extending it to open-ended tasks remains future work.

\section*{Acknowledgments}

Research was supported in part by the AI Institute for Molecular Discovery,
Synthetic Strategy, and Manufacturing: Molecule Maker Lab Institute (MMLI),
funded by U.S. National Science Foundation under Award 2505932, NSF IIS 25-37827,
and the Institute for Geospatial Understanding through an Integrative Discovery
Environment (I-GUIDE) by NSF under Award No. 2118329.

The research has used the Delta/DeltaAI advanced computing and data resource,
supported in part by the University of Illinois Urbana-Champaign and through
allocation \#250851 from the Advanced Cyberinfrastructure Coordination
Ecosystem: Services \& Support (ACCESS) program, which is supported by National
Science Foundation grants OAC 2320345, \#2138259, \#2138286, \#2138307,
\#2137603, and \#2138296.

\bibliography{references}
\bibliographystyle{icml2026}
\onecolumn
\raggedbottom
\appendix
\let\addcontentsline\AppendixAddContentsLine
\renewcommand{\contentsname}{Contents of Appendix}
\setcounter{tocdepth}{2}
\begin{multicols}{2}[\section*{\contentsname}]
\makeatletter
\@starttoc{toc}
\makeatother
\end{multicols}

\section{Training Procedure for \method}
\label{app:implementation_details}

\subsection{Training Algorithm and Hyperparameters}
Table~\ref{tab:hyperparams} lists the hyperparameters for one round of \method.
Algorithm~\ref{alg:method} gives the full training procedure.

\begin{algorithm}[H]
\caption{One round of \method}
\label{alg:method}
\small
\begin{algorithmic}[1]
\REQUIRE current model $\pi_{\theta_0}$; hyperparameters $k,\tau,k_D,S_{\mathrm{syn}},L,k_{\mathrm{sel}},N,K,\kappa,S_{\mathrm{opsd}}$
\STATE \textbf{Synthesizer training}
\STATE $G_\phi \leftarrow \pi_{\theta_0}$
\FOR{$s=1,\dots,S_{\mathrm{syn}}$}
  \STATE Sample $n_B$ groups of $n_G$ outputs $o\sim G_\phi(\cdot\mid I)$; parse $(x,c)$ (Eq.~\eqref{eq:synth})
  \FOR{each pair with $v(x,c)=1$ (Eq.~\eqref{eq:valid})}
    \STATE Sample $k$ responses each from $\pi_{\theta_0}(\cdot\mid x)$ and $\pi_{\theta_0}(\cdot\mid x,c)$
    \STATE Compute the gates (Eqs.~\eqref{eq:gates} and~\eqref{eq:completion}) and $D(x,c)$ (Eq.~\eqref{eq:div})
  \ENDFOR
  \STATE Compute $R(x,c)$ (Eq.~\eqref{eq:reward}); $R=0$ if $v(x,c)=0$
  \STATE Update $\phi$ by maximizing $\mathcal{J}(\phi)$ (Eq.~\eqref{eq:grpo})
\ENDFOR
\STATE \textbf{Problem bank}
\STATE Sample $N_{\mathrm{gen}}$ outputs from $G_\phi$; keep pairs with $v=1$
\STATE De-duplicate (Eq.~\eqref{eq:dedup}) and filter to obtain $\bank$
\STATE \textbf{Selection}
\STATE Score every pair in $\bank$ by $D_L(x,c)$ (Eq.~\eqref{eq:prefix_div})
\STATE Select $\Dtrain$ (Eq.~\eqref{eq:select})
\STATE \textbf{Distillation}
\STATE $\theta \leftarrow \theta_0$; minimize $\Lopsd(\theta)$ (Eq.~\eqref{eq:cd}) on $\Dtrain$ for $S_{\mathrm{opsd}}$ steps
\STATE \textbf{return} the checkpoint of $\pi_\theta$ with the highest validation accuracy \COMMENT{initializes the next round (Eq.~\eqref{eq:rounds})}
\end{algorithmic}
\end{algorithm}

\begin{table}[H]
\centering
\caption{\textbf{Hyperparameters of \method.}}
\label{tab:hyperparams}
\small
\begin{tabular}{@{}llp{8.6cm}l@{}}
\toprule
Stage & Symbol & Meaning & Value \\
\midrule
Divergence
& $m$ & size of each top-$m$ set in $U_t$ (Eq.~\eqref{eq:delta}) & $16$ \\
\midrule
\multirow{7}{*}{Synthesizer}
& $S_{\mathrm{syn}}$ & GRPO steps & $30$ \\
& $n_B$ & groups per GRPO step & $8$ \\
& $n_G$ & outputs per group (Eq.~\eqref{eq:adv}) & $8$ \\
& $\epsilon$ & clip ratio (Eq.~\eqref{eq:grpo}) & $0.2$ \\
& $\beta$ & coefficient of the low-variance KL penalty (Eq.~\eqref{eq:grpo}) & $0.02$ \\
& $\alpha$ & entropy coefficient (Eq.~\eqref{eq:grpo}) & $0.01$ \\
& $\varepsilon_A$ & constant in the advantage normalization (Eq.~\eqref{eq:adv}) & $10^{-6}$ \\
\midrule
\multirow{2}{*}{Validity gate}
& $\mathcal{I}_x$ & allowed problem length (Eq.~\eqref{eq:valid}) & $[20, 3{,}000]$ characters \\
& $\mathcal{I}_c$ & allowed hint length (Eq.~\eqref{eq:valid}) & $[16, 1{,}536]$ tokens \\
\midrule
\multirow{2}{*}{Answer gates}
& $k$ & student and teacher responses per pair (Eq.~\eqref{eq:counts}) & $10$ each \\
& $\tau$ & maximum truncated fraction per side (Eq.~\eqref{eq:completion}) & $0.2$ \\
\midrule
\multirow{2}{*}{Signal strength}
& $k_D$ & student responses scored by $D$ (Eq.~\eqref{eq:div}) & $4$ \\
& $n_0$ & minimum length of a scored response & $10$ tokens \\
\midrule
\multirow{5}{*}{Diversity}
& $g$ & size of a scoring group $\mathcal{G}(x)$ (Eq.~\eqref{eq:diversity}) & $8$ \\
& $\epsilon_{\mathrm{div}}$ & cosine-distance threshold of the clustering & $0.1$ \\
& $\lambda$ & weight of $\share$ (Eq.~\eqref{eq:reward}) & $1.0$ \\
& $M_{\mathrm{nov}}$ & size of the novelty memory $\mathcal{M}$ & $256$ \\
& $\gamma_{\mathrm{nov}}$ & cosine-similarity threshold of $\nov$ & $0.9$ \\
\midrule
\multirow{5}{*}{Problem bank}
& $N_{\mathrm{gen}}$ & generations sampled from the trained synthesizer & ${\sim}48{,}000$ \\
& $\gamma_{\mathrm{emb}}$ & embedding cosine threshold (Eq.~\eqref{eq:dedup}) & $0.95$ \\
& $\gamma_{\mathrm{jac}}$ & Jaccard threshold (Eq.~\eqref{eq:dedup}) & $0.7$ \\
& $B_{\max}$ & maximum number of de-duplicated problems & $12{,}000$ \\
& $|\bank|$ & bank size after the problem filters & ${\sim}8{,}000$ \\
\midrule
\multirow{3}{*}{Selection}
& $k_{\mathrm{sel}}$ & student prefixes per pair (Eq.~\eqref{eq:prefixes}) & $4$ \\
& $L$ & prefix length & $512$ tokens \\
& $N$ & selected pairs (Eq.~\eqref{eq:select}) & ${\sim}1{,}600$ (${\approx}20\%$ of $\bank$) \\
\midrule
\multirow{5}{*}{Distillation}
& $n_d$ & student responses per problem & $8$ \\
& $K$ & size of the teacher's top-$K$ support (Eq.~\eqref{eq:tail}) & $100$ \\
& $\kappa$ & per-term clip of the loss (Eq.~\eqref{eq:token_loss}) & $0.05$ \\
& -- & truncation threshold of the token-level importance sampling ratio & $2.0$ \\
& $S_{\mathrm{opsd}}$ & optimizer steps & $200$ \\
\bottomrule
\end{tabular}
\end{table}

\subsection{Synthesizer Training}
\label{app:synth_training}

\paragraph{Bilevel objective.}
Ideally, the synthesizer $G_\phi$ would be chosen so that distilling on its pairs maximizes the downstream performance $J$ of the student:
\begin{equation}
\max_\phi \; J\big(\pi_{\theta^*(\phi)}\big)
\quad \text{s.t.} \quad
\theta^*(\phi) \in \arg\min_\theta \Lopsd(\theta; G_\phi),
\label{eq:bilevel}
\end{equation}
where $\Lopsd(\theta;G_\phi)$ is the distillation loss of \S\ref{sec:distill} on pairs from $G_\phi$.
This is intractable: $J$ requires labeled data, and every evaluation requires a full distillation run.
We therefore solve the stages one after another within a round, and replace $J$ by a label-free reward that is computed with the fixed model $\pi_{\theta_0}$, together with embedding-based diversity factors.

\paragraph{Parsing and validity.}
A pair is parsed from a sampled output,
\begin{equation}
o\sim G_\phi(\cdot\mid I),
\qquad
(x,c)=\parse(o),
\label{eq:synth}
\end{equation}
where $\parse$ succeeds only if $o$ consists of exactly one block \texttt{<problem>}$x$\texttt{</problem>} followed by one block \texttt{<hint>}$c$\texttt{</hint>}.
A generation receives zero reward unless it passes a rule-based check
\begin{equation}
\begin{aligned}
v(x,c)={}&\ind\big[o\text{ finished and }\parse(o)\text{ succeeds}\big]\\
&\cdot\ind[x\in\mathcal{X}]\cdot\ind[c\in\mathcal{C}].
\end{aligned}
\label{eq:valid}
\end{equation}
$\mathcal{X}$ contains problems with character counts in $\mathcal{I}_x$ and excludes proof requests and multi-part problems.
$\mathcal{C}$ contains hints with token length in $\mathcal{I}_c$ and no explicit answer statement (\texttt{\textbackslash boxed}, ``final answer'', ``the answer is'', \ldots).

For a completed response $y$, $\ans(y)$ is the content of its last
\texttt{\textbackslash boxed\{\}}. Answers are grouped by symbolic equivalence.

\paragraph{Completion.}
Let $n_S$ and $n_T$ count the completed student and teacher responses
among the $k$ sampled on each side. The completion gate allows at most
a fraction $\tau$ of responses on either side to be truncated,
\begin{equation}
g_{\mathrm{fin}}=\ind\big[\min(n_S,n_T)\ge (1-\tau)k\big].
\label{eq:completion}
\end{equation}

\paragraph{Diversity.}
Because the synthesizer always receives the same instruction, GRPO can collapse onto a few problems that earn a high reward.
Two factors, computed from unit-norm embeddings $e(x)$ of the problem text, counteract this.
Generations are scored in groups $\mathcal{G}(x)$ of size $g$ that are formed from consecutive generations of a scoring batch and do not coincide with the GRPO groups.
Within each group, problems are clustered by average-linkage clustering with cosine-distance threshold $\epsilon_{\mathrm{div}}$; let $\cl(x)$ be the cluster of $x$.
A second factor compares $x$ with a memory $\mathcal{M}$ of the $M_{\mathrm{nov}}$ most recent valid problems from earlier steps:
\begin{equation}
\begin{aligned}
\share(x) &= \frac{\big|\{x'\in\mathcal{G}(x):\cl(x')=\cl(x)\}\big|}{|\mathcal{G}(x)|},\\
\nov(x) &= \frac{1}{|\mathcal{M}|}\sum_{x'\in\mathcal{M}}\ind\big[e(x)^{\top}e(x')\ge\gamma_{\mathrm{nov}}\big].
\end{aligned}
\label{eq:diversity}
\end{equation}

\paragraph{Full reward.}
We multiply the core reward in Eq.~\eqref{eq:reward_core} by the validity
and completion gates and the two diversity factors,
\begin{equation}
R(x,c)=v(x,c)\,g_{\mathrm{fin}}\,R_{\mathrm{core}}(x,c)\,
\max\{0,1-\lambda\share(x)\}\,(1-\nov(x)).
\label{eq:reward}
\end{equation}
Here $\lambda$ weights the within-group penalty.

\paragraph{GRPO update.}
We train $G_\phi$ with GRPO~\citep{shao2024deepseekmath} for $S_{\mathrm{syn}}$ steps.
Each step samples $n_B$ groups of $n_G$ outputs $o_1,\dots,o_{n_G}\sim G_{\phi_{\mathrm{old}}}(\cdot\mid I)$ and normalizes their rewards $R_i$ within the group,
\begin{equation}
A_i=\frac{R_i-\operatorname{mean}(R_{1:n_G})}{\operatorname{std}(R_{1:n_G})+\varepsilon_A}.
\label{eq:adv}
\end{equation}
With the token ratio $\rho_{i,t}=G_\phi(o_{i,t}\mid I,o_{i,<t})/G_{\phi_{\mathrm{old}}}(o_{i,t}\mid I,o_{i,<t})$, we maximize
\begin{equation}
\begin{aligned}
\mathcal{J}(\phi)=\hat{\mathbb{E}}_{i,t}\Big[&\min\big(\rho_{i,t}A_i,\ \clip(\rho_{i,t},1\!-\!\epsilon,1\!+\!\epsilon)A_i\big)\\
&-\beta\,\hat{d}_{i,t}+\alpha\,\mathcal{H}_{i,t}\Big],
\end{aligned}
\label{eq:grpo}
\end{equation}
where $\hat{\mathbb{E}}_{i,t}$ averages over all batch tokens, $\hat d_{i,t}$ is a low-variance estimate of the per-token KL divergence from $G_\phi$ to its initialization $\pi_{\theta_0}$, and $\mathcal{H}_{i,t}$ is the entropy of the synthesizer's predictive distribution at that token.

At the start of each round, we initialize the synthesizer from the
current student checkpoint. It samples at temperature 1.0 with at most
3,072 tokens. Each GRPO step makes a single update on all of its
$n_B n_G$ outputs, with learning rate $10^{-6}$ (AdamW, constant
schedule, weight decay 0.01, gradient-norm clipping at 1.0). The reward
is computed by a frozen copy of the round's starting model, which samples
the $k$ student and $k$ teacher responses at temperature 1.0, top-$p$
0.95 and top-$k$ 20 with at most 8,192 tokens each. Answers are compared
with a symbolic equivalence checker. Four reward workers each score a
quarter of every batch. Each worker forms its scoring groups
$\mathcal{G}(x)$ from consecutive generations of its quarter after
veRL's length balancing, and keeps its own memory $\mathcal{M}$.
Generations that fail the validity gate are clustered on their raw text
and count in their group. The embeddings $e(\cdot)$ come from
Qwen3-Embedding-4B (mean-pooled last hidden states, inputs truncated to
512 tokens, L2-normalized, no instruction prefix) and are also used for
de-duplication.

\subsection{Problem Bank and Selection}
\label{app:bank_selection}
The bank is sampled from the step-$S_{\mathrm{syn}}$ synthesizer at
temperature 1.0, top-$p$ 1.0, with at most 3,072 tokens. None of the
three answer gates (completion, consensus-strengthening, consensus-preserving) is applied to
the bank. We retain valid problem--hint pairs ($v(x,c)=1$).
We de-duplicate problems greedily in sampling order, keeping the first occurrence of each problem together with its hint.
With $W(x)$ the set of word tokens of $x$ and the Jaccard similarity $\operatorname{Jac}(W,W')=|W\cap W'|/|W\cup W'|$, a problem $x$ is kept only if
\begin{equation}
\begin{aligned}
&\max_{x'}\, e(x)^{\top}e(x')<\gamma_{\mathrm{emb}}\quad\text{and}\\
&\max_{x'}\,\operatorname{Jac}\big(W(x),W(x')\big)\le\gamma_{\mathrm{jac}},
\end{aligned}
\label{eq:dedup}
\end{equation}
where each maximum runs over the problems kept so far by its pass: the embedding pass runs first over all valid generations, and the Jaccard pass then runs over its survivors and stops after $B_{\max}$ problems.
Finally, rule-based problem filters cut each problem at its first triple line break and trim trailing meta-commentary.
They then discard problems outside the prescribed length range, problems that state an answer or contain multiple problems, malformed problems (e.g., unbalanced \LaTeX{}, references to a figure, no task specified), and near-duplicates of an earlier problem, as well as hints that degenerate into repetition.

The problem filters are the rule-based filters of
Ask-to-Distill; among others, they keep problems of 80--2,000
characters. For data selection, student response prefixes are sampled at temperature
1.0, top-$p$ 0.95 and top-$k$ 20.

\subsection{On-Policy Self-Distillation}
\label{app:distill_loss}

Let $p^T_t=\pi_{\theta_0}(\cdot\mid x,c,y_{<t})$, $p^S_{\theta,t}=\pi_\theta(\cdot\mid x,y_{<t})$, and let $K_t=\Top_K(p^T_t)$ be the teacher's top-$K$ tokens.
Both distributions are reduced to the support $K_t\cup\{\bot\}$, where the tail bucket $\bot$ holds the remaining mass:
\begin{equation}
q_t(v)=p_t(v)\ \ (v\in K_t),
\quad
q_t(\bot)=1-\textstyle\sum_{v\in K_t}p_t(v).
\label{eq:tail}
\end{equation}
The per-token loss is a clipped surrogate of the forward KL, $\KL(q^T_t\,\|\,q^S_{\theta,t})$, on this support. Following the official OPSD implementation~\citep{pmlr-v306-zhao26be}, each term is clipped from above at $\kappa$ before the sum:
\begin{equation}
\ell_t(\theta)=\sum_{b\in K_t\cup\{\bot\}}
\min\Big\{\kappa,\; q^T_t(b)\log\frac{q^T_t(b)}{q^S_{\theta,t}(b)}\Big\}.
\label{eq:token_loss}
\end{equation}
Terms with higher student probability are negative and never clipped. Thus $\ell_t$ can be negative and is not a divergence.
It equals $\KL(q^T_t\,\|\,q^S_{\theta,t})$ only if every term is at most $\kappa$, and without truncation and clipping it equals $\KL(p^T_t\,\|\,p^S_{\theta,t})$.

We average $\ell_t$ over the response tokens in each micro-batch of one or a few responses, then weight each micro-batch average by its response count.
Each round reuses its initial response samples for all optimizer updates.

We update all student parameters with vanilla OPSD (Eq.~\eqref{eq:cd}),
i.e., the clipped forward-KL objective of Eq.~\eqref{eq:token_loss},
which the Real-Data OPSD baseline (Appendix~\ref{sec:baseline_reproduction})
also minimizes. As in that
baseline, each per-token loss is multiplied by the token-level importance
sampling ratio between the training and the rollout policy, truncated at
2.0.
The student samples its rollouts at temperature 1.0, top-$p$ 0.95 and
top-$k$ 20, with at most 2,048 prompt and 16,384 response tokens. If the
teacher prompt and the response together exceed 18,432 tokens, the
teacher prompt is truncated from the left; the response is never
truncated. Each rollout round samples 160 problems (1,280 responses) and
makes 5 updates on mini-batches of 256 responses. The $N$ problems are
read in a fixed order, so the $S_{\mathrm{opsd}}$ steps make 4 passes
over $\Dtrain$. Within a mini-batch, responses are packed into
micro-batches of at most 18,432 tokens per GPU. We use AdamW with
learning rate $10^{-6}$, 5 warmup steps followed by a constant schedule,
weight decay 0.01, and gradient-norm clipping at 0.1.

\subsection{Training and Evaluation Prompts}
\label{app:prompts}

All prompts are single chat turns rendered with the model's chat template,
with thinking disabled. The boxes reproduce the prompts verbatim, with $x$ and $c$ marking where we
insert the problem and hint, respectively.

\paragraph{Synthesizer instruction $I$.}
The synthesizer receives a system message and a user message
(Eq.~\eqref{eq:synth}). The boxes preserve the line breaks in the original messages. Longer lines
also wrap to fit the width of the page.

\Needspace{4\baselineskip}
\textit{System message:}
\begin{promptbox}
Your job has two parts.\\
PART 1 - PROBLEM. Design one brand-new, non-trivial mathematical reasoning problem. It may come from any field of mathematics (algebra, geometry, number theory, combinatorics, probability, calculus, ...). Aim for a difficulty such that fewer than 30\% of advanced high-school students could solve it. It must be self-contained, have a single well-defined final answer, and require several non-obvious reasoning steps that build on each other. Avoid textbook cliches and famous contest problems. The problem statement itself must not contain the answer or any solution steps.\\
PART 2 - HINT. A student will attempt the problem WITHOUT seeing your hint. Separately, an expert tutor will read the problem together with your hint and then check the student\textquotesingle{}s work step by step, deciding at every step what the student should have written instead. Write the hint that best equips the tutor to spot and correct the student\textquotesingle{}s mistakes. You decide what it contains, for example the key idea or lemma, the plan of attack, the traps a student is likely to fall into, or intermediate results, but it must NOT reveal the final answer: do not state the final answer anywhere, do not write \textbackslash{}boxed\{\}, do not write \textquotesingle{}the answer is\textquotesingle{} or \textquotesingle{}final answer\textquotesingle{}, and stop any worked steps before the last computation that produces the final result. Be precise and correct. Keep the hint under 1000 words.\\
Output format (nothing before, between, or after the two blocks; no other commentary):\\
<problem>\\
...problem statement...\\
</problem>\\
<hint>\\
...hint for the tutor...\\
</hint>
\end{promptbox}

\textit{User message:}
\begin{promptbox}
Generate one new, challenging mathematical problem and its tutor hint now.
\end{promptbox}

\paragraph{Student prompt $u_S(x)$.}
The student receives one user message containing only the problem. The
same prompt is used in the synthesizer reward, in the selection, in
distillation and at evaluation (Appendix~\ref{sec:eval_protocol}).
\begin{promptbox}
$x$

\smallskip
Please reason step by step, and put your final answer within \textbackslash{}boxed\{\}.
\end{promptbox}

\Needspace{14\baselineskip}
\paragraph{Teacher prompt $u_T(x,c)$.}
One user message gives the teacher the hint as a reference solution and
omits the final answer.
\begin{promptbox}
Problem: $x$

\smallskip
Here is a reference solution to this problem:\\
=== Reference Solution Begin ===\\
$c$\\
=== Reference Solution End ===

\smallskip
After reading the reference solution above, make sure you understand the reasoning behind each step.

\smallskip
Please reason step by step, and put your final answer within \textbackslash{}boxed\{\}.
\end{promptbox}

\section{Experimental Setup and Data Checks}
\label{sec:baseline_reproduction}

We detail how we train and evaluate OPSD, GRPO, R-Zero, and G-Zero for the comparison in Table~\ref{tab:main_math_results}.

\subsection{DeepMath Baselines (OPSD and GRPO)}
Both \textbf{OPSD} and \textbf{GRPO} are trained on the human-curated \textbf{DeepMath} dataset filtered to competition difficulty levels 6--8 (\texttt{deepmath\_filtered\_level6\_8}; levels 7--10 for OLMo-3-7B), which provides paired mathematical problems, ground-truth final answers, and reference reasoning traces (distilled from DeepSeek-R1). Both use the E$^2$-OPSD training schedule~\citep{liu2026e2opsd} and our main recipe's learning rate, mini-batch size, and maximum completion length.

\begin{itemize}
\item \textbf{Real-Data OPSD (On-Policy Self-Distillation):} Given only the problem, the student policy generates $G=8$ on-policy rollouts per prompt ($T=1.0, \text{top-}p=0.95, \text{top-}k=20$, maximum completion length $16{,}384$ tokens). The teacher is a frozen copy of the initial base model (\texttt{teacher\_mode=frozen}) conditioned on the privileged reference solution and final answer (\texttt{privileged\_text\_mode=solution\_answer}). The teacher scores the student's sampled tokens along each rollout. We minimize the clipped forward-KL objective of Eq.~\eqref{eq:token_loss} on the teacher's top-$100$ tokens with a tail bucket for the remaining mass (\texttt{top\_k\_distill=100, distill\_add\_tail=true, jsd\_token\_clip=0.05}), with token-level importance sampling clipping threshold $2.0$.
\item \textbf{Real-Data GRPO (Group Relative Policy Optimization):} We train the policy with outcome-based reinforcement learning on the same DeepMath prompts and rollout settings ($G=8$, maximum completion length $16{,}384$). A rule-based mathematical verifier grades each rollout against the ground-truth answer ($r \in \{0, 1\}$, with $0$ for truncated generations). We normalize advantages within each group of $G=8$ (\texttt{norm\_adv\_by\_std=true}). The update uses clipped surrogate objectives ($\epsilon=0.2$) and a low-variance KL penalty ($\beta_{\text{KL}}=0.001$) against the reference model.
\item \textbf{Optimization Schedule:} Both methods perform full-parameter fine-tuning (\texttt{bfloat16} FSDP) for $360$ optimizer steps. Each round, $8$ GPUs sample $256$ prompts ($2{,}048$ trajectories), which are partitioned into PPO mini-batches of $32$ prompt groups ($8$ optimizer updates per rollout round). We use AdamW with learning rate $1\times 10^{-6}$, $100$ warmup steps, weight decay $0.01$, and gradient norm clipping at $0.1$. We save and evaluate checkpoints every $20$ steps.
\end{itemize}

\subsection{Zero-Data Baselines (R-Zero and G-Zero)}
We reproduce one complete self-evolution round of both \textbf{R-Zero} and \textbf{G-Zero} using their official open-source implementations, which we ported to local nodes with $8$ GPUs each and no external API dependencies:

\begin{itemize}
\item \textbf{R-Zero:} R-Zero co-evolves a \emph{Challenger} and a \emph{Solver} initialized from the same base model across five sequential stages. The Challenger targets problems near the Solver's current ability level, and the Solver earns a reward on each retained problem for producing its own majority answer.
\begin{enumerate}
\item \emph{Stage A (Challenger GRPO):} $4$ GPUs train the Challenger via GRPO for $6$ steps with rollout batch size $512$, group size $n=4$, global batch size $16$, and max response length $4{,}096$, while the remaining $4$ GPUs host frozen base-model vLLM solver servers that score generated problems via self-consistency and caller penalty rewards.
\item \emph{Stage B (Problem Generation):} As in the official script, the merged step-$5$ checkpoint of the Challenger samples ${\sim}32{,}000$ candidate math problems across $8$ shards, of which ${\sim}8{,}000$ parse into a valid problem.
\item \emph{Stage C (Solver Majority Voting):} The frozen base model samples $9$ solutions per parsed candidate problem to determine the majority answer (the pseudo-label) and its share of samples (the uncertainty score).
\item \emph{Stage D (Difficulty Filtering):} We retain only problems with a vote share in $[0.3, 0.8]$ for training.
\item \emph{Stage E (Solver GRPO):} We run $20$ full-parameter GRPO steps on the filtered data (rollout batch size $512$, actor global batch size $128$, max response length $4{,}096$), saving, merging, and evaluating at steps $10$ and $20$.
\end{enumerate}

\item \textbf{G-Zero:} G-Zero trains a \emph{Proposer} that jointly generates a math problem and a brief guiding hint ($\texttt{<question>} \dots \texttt{</question>}\texttt{<hint>} \dots \texttt{</hint>}$), followed by offline preference pair construction and DPO training of the \emph{Generator}, its solver, using LoRA ($r=32, \alpha=32$ on all attention and MLP projections):
\begin{enumerate}
\item \emph{Phase 1 (Proposer GRPO):} The Proposer is trained with LoRA ($r=32$) for $6$ GRPO steps (batch size $8$, group size $G=16$, $\text{lr}=4\times 10^{-5}$, max tokens $8{,}192$). For each generated problem--hint pair $(q, h)$, the base Generator samples an unassisted solution $a_{\text{hard}} \sim \pi_0(\cdot \mid q)$ at $T=0.7$, and the reward is computed from the log-probability gap $\delta = \frac{1}{|a_{\text{hard}}|}\big(\log \pi_0(a_{\text{hard}} \mid q) - \log \pi_0(a_{\text{hard}} \mid q, h)\big)$ (clipped at $-5.0$), regularized by a hint length penalty ($\text{target}=200$ chars, $\lambda=0.03$) and a threshold on self-BLEU for diversity ($0.5$).
\item \emph{Phase 2 (Pool \& Preference Filtering):} The Proposer draws ${\sim}32{,}000$ samples ($T=1.0$), which yield ${\sim}2{,}000$ valid candidate $(q, h)$ pairs. For each valid pair, the base Generator samples an unassisted trajectory $a_{\text{hard}} \sim \pi_0(\cdot \mid q)$ (rejected $y_l$) and a hint-assisted trajectory $a_{\text{assisted}} \sim \pi_0(\cdot \mid q, h)$ (chosen $y_w$) at $T=0.7$, both evaluated under the unhinted prompt $q$. We retain the lowest $50\%$ by $\delta$ (the largest hint-induced likelihood gains) and apply rule-based filters (chosen length in $[100, 10{,}000]$ chars, length ratio $|y_w|/|y_l| \le 2.5$, zlib compression ratio $\ge 0.15$ to remove repetition, prefix overlap $<30$ chars, and no chat role markers).
\item \emph{Phase 3 (Generator DPO):} We train the Generator with DPO ($\beta_{\text{DPO}}=2.0$, $\text{lr}=1\times 10^{-5}$) for $50$ steps using all ${\sim}400$ retained pairs at each step (about $20{,}000$ pair updates in total). Every $10$ steps we merge the LoRA adapters into the base weights and evaluate the resulting Generator checkpoint.
\end{enumerate}
\end{itemize}

\begin{table}[!htbp]
\centering
\caption{\textbf{Training configurations and hyperparameters of our method
and reproduced baselines.}}
\label{tab:baseline_hyperparams}

\begingroup
\footnotesize
\setlength{\tabcolsep}{3pt}
\renewcommand{\arraystretch}{1.18}

\begin{tabularx}{\textwidth}{
    @{}l
    *{5}{>{\centering\arraybackslash}X}
    @{}
}
\toprule
\textbf{Configuration}
& \textbf{\ours}
& \textbf{Real-Data}
& \textbf{Real-Data}
& \textbf{R-Zero}
& \textbf{G-Zero} \\
& \textbf{(OPSD)}
& \textbf{OPSD}
& \textbf{GRPO}
& & \\
\midrule

Data source
& Synthetic $(q,h)$
& DeepMath L6--8$^{a}$
& DeepMath L6--8$^{a}$
& Synthetic $q$
& Synthetic $(q,h)$ \\

Supervision
& Label-free
& R1 sol.\ + ans.
& GT answer
& Label-free
& Label-free \\

Candidate pool
& ${\sim}48{,}000\,{\to}\,{\sim}8{,}000$
& ${\sim}60{,}000$
& ${\sim}60{,}000$
& ${\sim}32{,}000\,{\to}\,{\sim}8{,}000$
& ${\sim}32{,}000\,{\to}\,{\sim}2{,}000$ \\

Retained data
& ${\sim}1{,}600$
& Fixed
& Fixed
& Acc.\ filter$^{b}$
& ${\sim}400$ pairs \\

\midrule

Synthesizer objective
& GRPO
& --
& --
& GRPO
& GRPO (LoRA) \\

Synthesizer steps
& $30$
& --
& --
& $6$
& $6$ \\

Solver objective
& On-policy KL
& On-policy KL
& Outcome RL
& Outcome RL
& Offline DPO$^{c}$ \\

Solver update
& Full FT
& Full FT
& Full FT
& Full FT
& LoRA$^{d}$ \\

\midrule

Rollout batch$^{e}$
& $160$
& $256$
& $256$
& $512$
& ${\sim}400$ pairs \\

Mini-batch size
& $32$
& $32$
& $32$
& $128$
& ${\sim}400$ pairs \\

Solver learning rate
& $10^{-6}$
& $10^{-6}$
& $10^{-6}$
& $10^{-6}$
& $10^{-5}$ \\

Max.\ completion length
& $16{,}384$
& $16{,}384$
& $16{,}384$
& $4{,}096$
& $8{,}192$ \\

Solver steps
& $200$
& $360$
& $360$
& $20$
& $50$ \\

Evaluation steps
& Every $10$
& Every $20$
& Every $20$
& Every $10$
& Every $10$ \\

\bottomrule
\end{tabularx}

\vspace{4pt}
\begin{minipage}{\textwidth}
\fontsize{8}{9.5}\selectfont
\raggedright
\textit{Notes.}
Full FT uses bf16.
$^{a}$L7--10 for OLMo-3-7B, as in E$^2$-OPSD~\citep{liu2026e2opsd}.
$^{b}$Retain problems with accuracy in $[0.3,0.8]$.
$^{c}$DPO uses $\beta=2.0$.
$^{d}$Solver LoRA uses $r=32$ and $\alpha=32$.
$^{e}$The first three methods use $G=8$ rollouts per prompt,
and their rollout and mini-batch sizes count prompts.
\ours{} makes five optimizer steps per round and is evaluated at 20 checkpoints;
Real-Data OPSD and GRPO make eight per round with 100 warmup steps,
following E$^2$-OPSD.
R-Zero samples $n=5$ responses per problem, counts its sizes in problems,
and makes four optimizer steps per solver step.
G-Zero trains on all retained pairs at each optimizer step,
about $20{,}000$ pair updates in total.
\end{minipage}

\endgroup
\end{table}

\subsection{Unified Evaluation Protocol}
\label{sec:eval_protocol}
Because RL and self-distillation methods can exhibit non-monotonic dynamics or late-stage drift, evaluating only the final checkpoint can be misleading. We evaluate \emph{all} intermediate checkpoints in Table~\ref{tab:baseline_hyperparams} under a strictly unified long-context protocol. Because all of our training problems are synthesized, there is no held-out validation set. We therefore use AMC23 for validation. Table~\ref{tab:main_math_results} reports each method's checkpoint with the highest AMC23 accuracy, and AIME24, AIME25, and HMMT25 serve as test benchmarks. This rule also selects the starting checkpoint for each subsequent round.
\begin{itemize}
 \item \textbf{Benchmarks:} Four competition-level mathematical reasoning benchmarks: \textbf{AMC23} ($83$ problems: AMC~12 problems from 2022 and 2023, rewritten to have integer answers, as collected in AIMO's validation set~\citep{aimo2024amc}), \textbf{AIME24} ($30$ problems), \textbf{AIME25} ($30$ problems), and \textbf{HMMT25} ($30$ problems), reporting accuracy on each benchmark separately and the unweighted average accuracy across all four benchmarks (\textbf{Avg.}).
 \item \textbf{Sampling and Context Budget:} For every problem and every checkpoint, we run $3$ independent random seeds ($\{17, 42, 1234\}$), sampling $n=16$ trajectories per seed ($48$ rollouts per problem in total) using temperature $T=0.6$, $\text{top-}p=0.95$, $\text{top-}k=20$, maximum prompt length $2{,}048$, and a maximum completion budget of \textbf{$38{,}912$ tokens} ($40{,}960$ total context length). Thinking mode is disabled for all three instruction models (\texttt{Qwen3-4B-Instruct-2507}, \texttt{OLMo-3-7B-Instruct}, and \texttt{Ministral-3-8B-Instruct-2512}).
\item \textbf{Grading and Seeding:} The same symbolic mathematical equivalence verifier grades all outputs (\texttt{verl\_reward}). Per-request random seeds are deterministically hashed from $(\text{seed}, \text{problem UID}, \text{sample index})$ and verified via a manifest checksum, so all checkpoints use identical sampling seeds and evaluation is exactly reproducible.
\end{itemize}

\paragraph{Metric aggregation.}
For benchmark $B$ and evaluation seed $s$, let $c_{ijs}$ equal 1 if
the verifier accepts the final answer of sample $j$ for problem $i$,
and 0 otherwise. We compute
\begin{equation}
  \operatorname{average@}k(B,s)
  = \frac{1}{|B|}\sum_{i\in B}\frac{1}{k}\sum_{j=1}^{k} c_{ijs}.
  \label{eq:average_at_k}
\end{equation}
For Table~\ref{tab:main_math_results}, we use $k=16$ and report scores
as percentages. Within each seed, the Avg.\ column weights the four
benchmarks equally. We report the mean and standard deviation across
the three evaluation seeds for each column.

\paragraph{Sampling-budget metrics.}
For the pass@$k$ and maj@$k$ analysis (Figure~\ref{fig:passk-majk-main}),
we draw $n=256$ samples per problem and compute every budget
$k\in\{1,2,4,\ldots,256\}$ from these samples; we do not run a separate
evaluation for each $k$. The samples use the checkpoints reported in
Table~\ref{tab:main_math_results} and the same decoding settings and
completion budget as the main evaluation above. For problem $i$, let $a_{ij}$ be the extracted
final answer of sample $j$, let $V_i(a)$ be the verifier's binary
correctness score, and let $c_i=\sum_{j=1}^{n}V_i(a_{ij})$ be the number of
correct samples. We use the unbiased estimator of \citet{chen2021codex},
\begin{equation}
  \operatorname{pass@}k(B)
  = \frac{1}{|B|}\sum_{i\in B}\left[1-\binom{n-c_i}{k}\Big/\binom{n}{k}\right],
  \label{eq:pass_at_k}
\end{equation}
which for $k=n$ is the fraction of problems with at least one correct
sample. For maj@$k$ with $k<n$, we draw many random subsets
$J\subseteq\{1,\ldots,n\}$ of $k$ distinct samples, take a mode
$\hat a_i(J)$ of $\{a_{ij}\}_{j\in J}$ as the majority answer, and average
its correctness over the subsets:
\begin{equation}
  \operatorname{maj@}k(B)
  = \frac{1}{|B|}\sum_{i\in B}\mathbb{E}_{J}\Big[V_i\big(\hat a_i(J)\big)\Big].
  \label{eq:maj_at_k}
\end{equation}
At the full sampling budget ($k=n$), the vote is taken over all 256 responses to the problem.

\subsection{Contamination Analysis of Synthesized Problems}
\label{app:contamination}

The synthesizer is initialized from the model under evaluation, so it could
reproduce evaluation problems that the model saw during pretraining, and
distilling on such problems would inflate the reported gains. We therefore
compare the $N\approx1{,}600$ selected problem--hint pairs of each main run
(Qwen3-4B-Instruct-2507, OLMo-3-7B-Instruct, and
Ministral-3-8B-Instruct-2512) with all 173 evaluation problems: 83 from
AMC23 and 30 each from AIME24, AIME25, and HMMT25. We check both the
problems, which the student sees, and the hints, which only the teacher
sees.

\begin{table}[!htbp]
\centering
\caption{\textbf{N-gram contamination check of training data against the 173
evaluation problems (AMC23, AIME24, AIME25, and HMMT25).} Counts give the number of evaluation problems meeting each criterion for
the training corpus. \emph{Non-template} ignores 13-grams that occur in at least
five distinct problems of public math datasets. An evaluation problem is
\emph{covered} when a single training document contains at least half of its
13-grams. \emph{Max cov.} is the largest such fraction and \emph{Max sim.} the
largest TF-IDF cosine similarity between an evaluation problem and a
training document. Size-matched rows average five random draws of 1,600 problems. Token
counts use normalized text.}
\label{tab:contamination}
\small
\setlength{\tabcolsep}{3pt}
\begin{tabular*}{\linewidth}{@{\extracolsep{\fill}}lrrrrrrrr@{}}
\toprule
& & & \multicolumn{2}{c}{13-gram hit} & & & & \\
\cmidrule(lr){4-5}
Training corpus & Size & Med.\ tokens & Any & Non-template & 50-char hit & Covered & Max cov. & Max sim. \\
\midrule
\multicolumn{9}{@{}l}{\emph{\method, synthesized problems}} \\
\quad Qwen3-4B-Instruct-2507 & ${\sim}$1,600 & 159 & 11 & 2 & 24 & 0 & 0.17 & 0.45 \\
\quad OLMo-3-7B-Instruct & ${\sim}$1,600 & 80 & 1 & 1 & 5 & 0 & 0.11 & 0.40 \\
\quad Ministral-3-8B-Instruct-2512 & ${\sim}$1,600 & 250 & 1 & 1 & 1 & 0 & 0.06 & 0.23 \\
\midrule
\multicolumn{9}{@{}l}{\emph{\method, synthesized hints}} \\
\quad Qwen3-4B-Instruct-2507 & ${\sim}$1,600 & 641 & 0 & 0 & 0 & 0 & 0.00 & 0.23 \\
\quad OLMo-3-7B-Instruct & ${\sim}$1,600 & 118 & 0 & 0 & 0 & 0 & 0.00 & 0.23 \\
\quad Ministral-3-8B-Instruct-2512 & ${\sim}$1,600 & 871 & 0 & 0 & 0 & 0 & 0.00 & 0.17 \\
\midrule
\multicolumn{9}{@{}l}{\emph{Public datasets, size-matched}} \\
\quad MATH & 1,600 & 31 & 16.8 & 0.6 & 29.2 & 0.0 & 0.12 & 0.59 \\
\quad DAPO-Math-17k & 1,600 & 50 & 36.4 & 12.2 & 41.8 & 5.8 & 1.00 & 1.00 \\
\midrule
\multicolumn{9}{@{}l}{\emph{Public datasets, full}} \\
\quad MATH (train and test) & 12,500 & 31 & 31 & 9 & 43 & 0 & 0.29 & 0.67 \\
\quad DAPO-Math-17k (English) & 14,020 & 50 & 81 & 68 & 94 & 47 & 1.00 & 1.00 \\
\quad AIME 1983--2023 & 919 & 59 & 31 & 9 & 40 & 0 & 0.44 & 0.49 \\
\midrule
\multicolumn{9}{@{}l}{\emph{Positive control}} \\
\quad AIME 2024, independent copy & 14 & 56 & 23 & 14 & 34 & 13 & 1.00 & 1.00 \\
\bottomrule
\end{tabular*}
\end{table}

\paragraph{N-gram overlap.}
We normalize all texts in the same way: we remove LaTeX formatting commands
and diagram code, unify equivalent macros, lower-case the text, and split it
into words, numbers, and operators. Let $G_n(\cdot)$ denote the set of word
$n$-grams of a text. For an evaluation problem $b$ and a training corpus
$\mathcal{C}$, we report four criteria:
(i) a \emph{13-gram hit}, $G_{13}(b)\cap G_{13}(d)\neq\emptyset$ for some
$d\in\mathcal{C}$, following the 13-gram overlap criterion of
\citet{brown2020gpt3};
(ii) the same hit with \emph{template} 13-grams ignored, where a template is
a phrase that occurs in at least five distinct problems of MATH,
DAPO-Math-17k, or past AIME exams, such as ``\ldots can be written as
$\frac{m}{n}$, where $m$ and $n$ are relatively prime positive integers.
Find $m+n$'';
(iii) a \emph{50-character hit}, a shared substring of at least 50
characters; and
(iv) the \emph{coverage}
$\max_{d\in\mathcal{C}}|G_{13}(b)\cap G_{13}(d)|/|G_{13}(b)|$. We call $b$
\emph{covered} when its coverage is at least $0.5$.
A problem with fewer than 13 tokens is matched on its full token sequence.
To calibrate these numbers, we run the same check on MATH
\citep{hendrycks2021math}, DAPO-Math-17k \citep{yu2025dapo}, and AIME
1983--2023, and on random subsets of 1,600 problems from MATH and
DAPO-Math-17k. Our positive control consists of 14 AIME 2024 problems from an
independently collected AIME dataset. All 14 problems in this control are copies of problems in the AIME24
evaluation set.

\paragraph{Results.}
For all three models, no evaluation problem is covered by a synthesized
problem, and the largest coverage is 0.17 (Table~\ref{tab:contamination}).
None of the 13-gram hits comes from a shared problem. For Qwen3-4B, nine of
the 11 hits are AIME problems that share only the answer-format template
quoted above, all with the same synthesized problem. A variant of this
template (``\ldots can be expressed as $\frac{m}{n}$\ldots'') is also the
longest shared substring, at 93 characters. The other two Qwen3-4B hits and
the single Ministral-3-8B hit are formula fragments in AMC23 problems: the
Manhattan distance $|x_1-x_2|+|y_1-y_2|$ and the sum $\sum_{k=0}^{n-1}x_k$.
The single OLMo-3-7B hit is the phrase ``\ldots-digit positive integers that
use each of the digits $1,2,3,4,5,6$\ldots'', which it shares with an AIME25
problem; we examine this pair in the semantic review below. No HMMT25
problem has a 13-gram hit for any model. The hints share no 13-gram and no
50-character substring with any evaluation problem.
Size-matched subsets of MATH and DAPO-Math-17k produce 16.8 and 36.4 13-gram
hits, more than any synthesized set, even though their problems are shorter.
With templates ignored, they produce 0.6 and 12.2 hits, compared with 2, 1,
and 1 for the synthesized problems of Qwen3-4B, OLMo-3-7B, and
Ministral-3-8B. The full DAPO-Math-17k covers 47 of the 83 AMC23 problems.
The check flags 13 of the 14 positive-control problems as covered. The
remaining problem differs from its AIME24 version only in word order
(``incenter $I$ and circumcenter $O$'' versus ``circumcenter $O$ and incenter
$I$''), which exact n-gram matching cannot detect. Its TF-IDF similarity to
the AIME24 version is 0.87, whereas no synthesized problem of any model
exceeds 0.45 with any evaluation problem.

\paragraph{Semantic review.}
N-gram matching misses problems with altered wording or numbers.
For each evaluation problem, we therefore collect the synthesized problems
closest to it by TF-IDF similarity (top 5), by shared 8-grams (top 3), and by
shared 50-character substrings. This gives 911, 903, and 922 pairs for
Qwen3-4B, OLMo-3-7B, and Ministral-3-8B. An LLM judge (Claude Opus 5.5) rates
each pair on a five-point scale: 0, unrelated; 1, same area only; 2, shares a
setup or technique but asks for a different result; 3, the same problem with
changed numbers or minor conditions; 4, the same problem. Because retrieval is
lexical, the judge also searches all of the model's ${\sim}$1,600 synthesized problems
for the distinctive objects, constants, and structure of each evaluation
problem. Any pair rated 3 or higher would be re-rated by three independent
judges. In addition, the four pairs that share a non-template 13-gram are
re-rated by three independent judges regardless of their first rating.
No judge rates any pair above 2. In the first review, the most similar
synthesized problem, whether retrieved or found by the search, is rated 2
for 30, 35, and 26 of the 173 evaluation problems for the three models, and
0 or 1 for the rest.
Pairs rated 2 share one component with an evaluation
problem but ask for a different result. For example, the OLMo-3-7B problem
with the 13-gram hit asks for the sum of all seven-digit numbers that use each
of $1,\dots,7$ once and are divisible by 11, whereas the AIME25 problem counts
the eight-digit numbers that use each of $1,\dots,8$ once and are divisible
by 22. Both rely on the alternating-sum test for 11, but solving one does not
give the answer to the other. Similarly, a Qwen3-4B problem uses the line
through the incenter perpendicular to $AI$, as an AIME24 problem does, but
uses different givens and asks for $\angle BAC$ instead of $AB\cdot AC$.

\paragraph{Novelty with respect to public data.}
In the reverse direction, no synthesized problem of any model shares half of
its 13-grams with any single problem of MATH, DAPO-Math-17k, or AIME
1983--2023; the largest such fraction is 0.25. The synthesizers therefore write new problems rather than reproducing
problems from these public datasets.

\paragraph{Scope.}
This analysis covers the training data that \method adds. It cannot rule out
that the starting checkpoints saw the evaluation problems during
pretraining. The Base model and every method trained from it would share that exposure.

\section{Supplementary Experimental Results}

\subsection{Iterative Training by Benchmark}
\label{sec:iterative_train_per_bench}
\begin{figure}[H]
  \centering
  \begin{minipage}[c]{.285\linewidth}
    \raggedright
Figure~\ref{fig:iterative_training_benchmarks} shows per-benchmark accuracy
after each training round on Qwen3-4B-Instruct-2507. Each round starts from the previous round's best checkpoint on AMC23. Every benchmark improves
in every round: from 85.6\% to 90.0\% on AMC23, from 61.4\% to 66.6\% on
AIME24, from 47.1\% to 59.0\% on AIME25, and from 28.9\% to 34.9\% on
HMMT25.
  \end{minipage}\hfill
  \begin{minipage}[c]{.69\linewidth}
    \includegraphics[width=\linewidth]{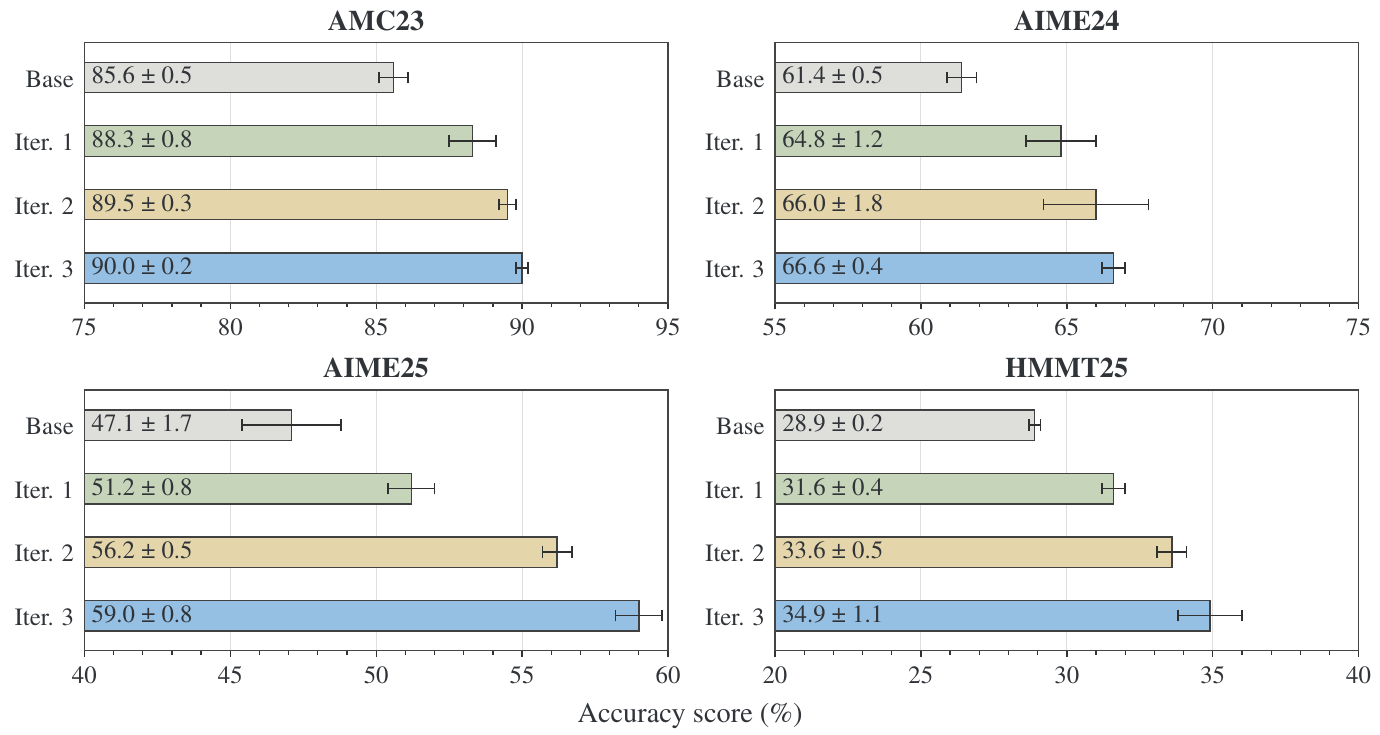}
  \end{minipage}
  \caption{\textbf{Per-benchmark accuracy across self-distillation rounds.}
    Bars show average@16 accuracy for Qwen3-4B-Instruct-2507 before training
    (Base) and after each round of self-distillation (Iter.~1--3).
    Error bars show standard deviations over three evaluation seeds. Across the four benchmarks, mean accuracy (\%) rises from $55.7\pm0.4$ at Base to $59.0\pm0.2$, $61.3\pm0.5$, and $62.6\pm0.4$ after rounds 1--3.
    Each panel spans 20 percentage points, with the lower limit of the accuracy axis set separately for each benchmark.}
  \label{fig:iterative_training_benchmarks}
\end{figure}

\subsection{Teacher-Context Ablation by Benchmark}
\label{sec:context_dynamics_per_bench}
\begin{figure}[H]
  \centering
  \begin{minipage}[c]{.285\linewidth}
    \raggedright
Figure~\ref{fig:teacher_context_benchmarks} breaks the teacher-context
ablation of Figure~\ref{fig:teacher_context_avg} down by benchmark, as
changes from the base model. The teacher sees either the self-written
hint, the majority answer of 10 student samples, or a full solution that
reaches this answer. By the end of training, the full-solution context is
below the base model on every benchmark.
  \end{minipage}\hfill
  \begin{minipage}[c]{.69\linewidth}
    \includegraphics[width=\linewidth]{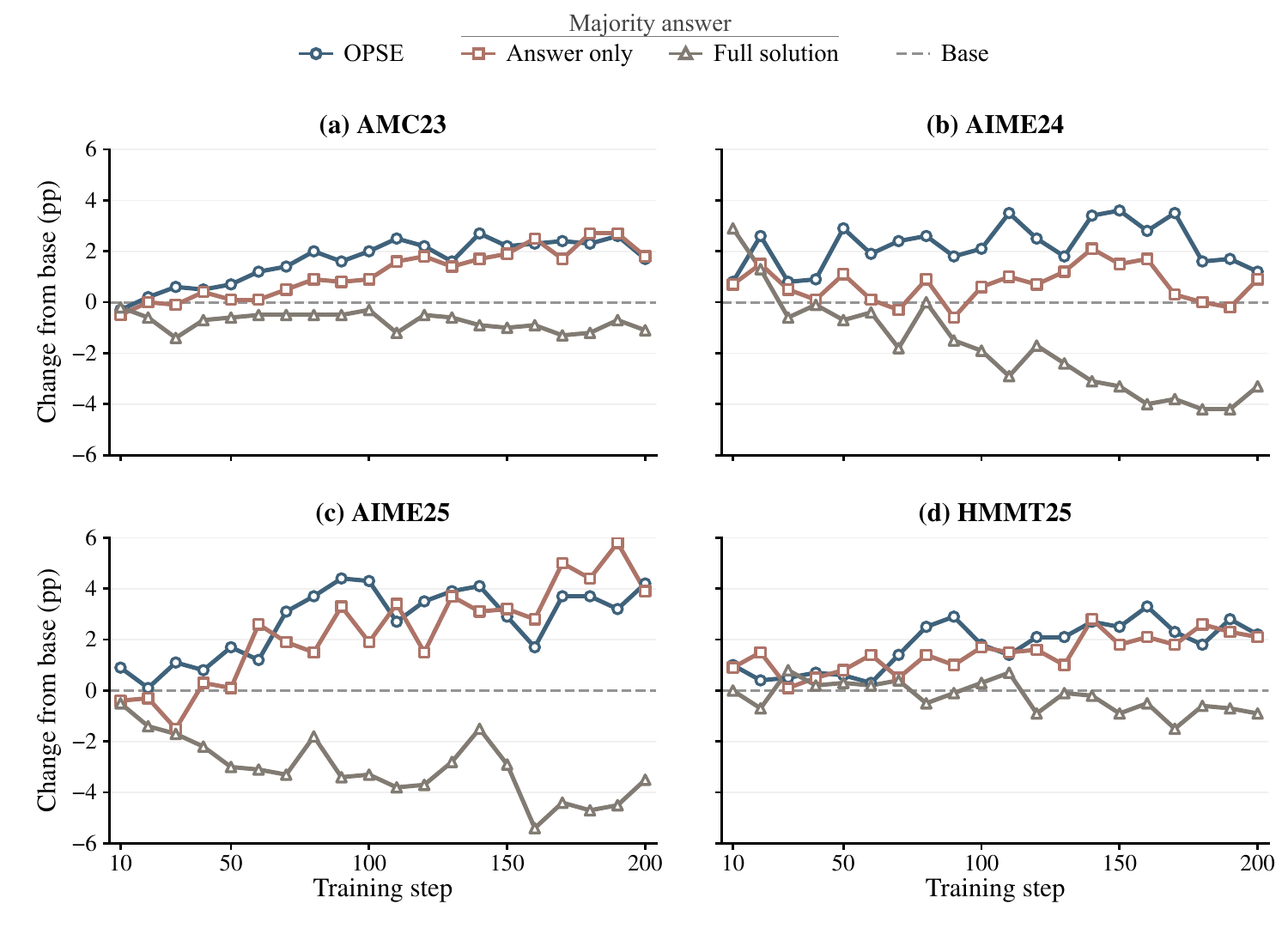}
  \end{minipage}
  \caption{\textbf{Per-benchmark training dynamics under different
    teacher contexts.} Scores give percentage-point changes from the base model.}
    \label{fig:teacher_context_benchmarks}
\end{figure}

\subsection{Compatibility with OPSD Variants}
\label{sec:distillation_variants}

\begin{table}[H]
\centering
\caption{\textbf{Math reasoning accuracy (\%) when combining \ours{}
with different distillation methods.} Avg.\ is the unweighted mean
across the four benchmarks and also includes AMC23, whose accuracy we use to select the checkpoint for each run.}
\label{tab:objectives}
\small
\setlength{\tabcolsep}{3pt}
\begin{tabular*}{0.84\linewidth}{@{\extracolsep{\fill}}lccccc@{}}
\toprule
Method & AMC23 & AIME24 & AIME25 & HMMT25 & Avg. \\
\midrule
Base &
85.6{\scriptsize$\pm$0.5} & 61.4{\scriptsize$\pm$0.5} & 47.1{\scriptsize$\pm$1.7} & 28.9{\scriptsize$\pm$0.2} & 55.7{\scriptsize$\pm$0.4} \\
\midrule
OPSD
& 88.3{\scriptsize$\pm$0.8}
& \textbf{64.8}{\scriptsize$\pm$1.2}
& 51.2{\scriptsize$\pm$0.8}
& 31.6{\scriptsize$\pm$0.4}
& 59.0{\scriptsize$\pm$0.2} \\
OPSD + EOPD
& 85.5{\scriptsize$\pm$0.4}
& 62.9{\scriptsize$\pm$0.8}
& 47.4{\scriptsize$\pm$1.9}
& 29.0{\scriptsize$\pm$0.3}
& 56.2{\scriptsize$\pm$0.4} \\
EAD
& \textbf{89.2}{\scriptsize$\pm$0.2}
& \textbf{64.8}{\scriptsize$\pm$1.2}
& \textbf{56.0}{\scriptsize$\pm$1.1}
& \textbf{32.8}{\scriptsize$\pm$0.5}
& \textbf{60.7}{\scriptsize$\pm$0.4} \\
\bottomrule
\end{tabular*}
\end{table}

Our main experiments use vanilla OPSD as the default distillation
update. Since \method generates and selects problem--hint pairs before
distillation, the same self-supervision can be used with different
OPSD variants. To test this compatibility, we keep the synthesis and
selection procedure fixed and compare vanilla OPSD with two
entropy-aware variants. \emph{OPSD + EOPD} adapts entropy-aware on-policy
distillation \citep{jin2026eopd} to self-distillation, following
\citet{liu2026e2opsd}: it combines reverse KL with forward KL at tokens
where the teacher's entropy is high. \emph{EAD} is the entropy-aware
distillation of E$^2$-OPSD \citep{liu2026e2opsd}: at each token, the sign
of the student--teacher entropy gap
$\Delta_t=H(p^S_{\theta,t})-H(p^T_t)$ selects the divergence, forward KL
when $\Delta_t\le 0$ and reverse KL when $\Delta_t>0$, and its magnitude
weights the update. In each setting, the student receives only the
problem, while the teacher also receives the generated hint.

As shown in Table~\ref{tab:objectives}, \method with vanilla OPSD
achieves an average accuracy of 59.0\%. Using EAD raises this to
60.7\%, a gain of 1.7 percentage points, with the largest improvement
on AIME25 (51.2\% to 56.0\%). OPSD with EOPD achieves 56.2\%,
so the benefit depends on the choice of distillation update.
The gains with EAD show that improvements to the OPSD update can complement
the supervision that \method generates from its own problems and hints.

\subsection{Case Study: A Generated Problem and Its Hint}
\label{app:trail_case_study}
\begin{table}[H]
\centering
\caption{\textbf{Counting pairs of trails that share an endpoint.}
The student sees the problem. The teacher also sees a hint that relates
trail pairs to node degrees. We chose a short hint for illustration.
The median across roughly 1,600 Qwen3-4B-Instruct-2507 training pairs is
641 tokens after normalization (Table~\ref{tab:contamination}).}
\label{tab:trail_hint}
\small
\begin{tabularx}{\linewidth}{@{}>{\raggedright\arraybackslash}X@{\hspace{1.5em}}>{\raggedright\arraybackslash}X@{}}
\toprule
\textbf{Generated problem} & \textbf{Generated hint} \\
\midrule
A certain forest preserve has a network of 20 distinct trails, each
connecting two distinct points (nodes) where animals gather. No trail
connects a node to itself, and no three trails form a triangle (i.e.,
there are no three mutually connected nodes). There are exactly 15 pairs
of trails that share a single common node, and each trail shares at most
one node with every other trail. Determine the maximum number of trails
that could possibly intersect at a single node---that is, the maximum
possible number of trails that share a common endpoint at one node---under
these constraints.\par\smallskip
\emph{Note: Do not assume symmetry or balance in node degrees. All given
data must be used and any assumptions must be justified.}
&
\textbf{1. Translate to a graph.}\newline Nodes are gathering points, trails are
edges. Sharing at most one node rules out parallel edges: a simple graph.\par\smallskip
\textbf{2. Count sharing pairs.}\newline A node of degree $d$ gives
$\binom{d}{2}$ pairs, so $\sum_v \binom{d_v}{2}=15$, each pair counted once.\par\smallskip
\textbf{3. Bound one node.}\newline Every other term is $\geq 0$, so one node's
term can't exceed 15.\par\smallskip
\textbf{4. Show it is reachable.}\newline Let one node do all the sharing; keep
every other trail isolated, using all 20.\par\smallskip
\textbf{5. Check every condition.}\newline No loops, no double edges, no
triangle. Which constraint actually binds? \\
\bottomrule
\end{tabularx}
\end{table}

\subsubsection*{What the hint contributes}
Suppose the student starts by drawing several trails through one point.
The hint gives the teacher a way to continue from that drawing: the second
trail forms one pair with the first, the third forms two more, and each new
trail pairs with every earlier one at that point. If the student instead
starts with the degree sum $\sum_v d_v=40$, the same hint identifies the
count that uses the other given number: $\sum_v\binom{d_v}{2}=15$.
Each pair appears once because two distinct trails share at most one endpoint.
A final answer of six gives no clue about which quantity to count.
A worked solution could present the degree argument from the outset; the
hint leaves the teacher free to develop the student's drawing into the same
argument. It also flags a separate obligation: an upper bound alone does
not show that a network with all 20 trails can attain it.

\subsubsection*{Solution}
Six trails at one node account for exactly $\binom{6}{2}=15$ pairs.
A seventh trail at that node would add six more pairs, exceeding the total.
To attain six, join a central node to six distinct leaves. This already
accounts for all 15 pairs, so attaching another trail even to a leaf would
create an extra pair there. Place each of the remaining 14 trails between
two fresh nodes instead. The resulting network uses all 20 trails, has no
loops, parallel edges, or triangles, and attains the maximum of $\boxed{6}$.

\Needspace{.43\textheight}
\subsection{Compute Efficiency}
\label{app:compute_efficiency}
\begin{figure}[H]
  \centering
  \begin{minipage}[c]{.44\linewidth}
    \raggedright
\method reaches 57.8\% mean accuracy with $11.9\times10^{18}$ FLOPs,
of which 31\% go to producing and filtering its training data.
R-Zero spends about the same amount on solver training as \method
($8.2\times10^{18}$ FLOPs each), uses 24\% more FLOPs in total, and
reaches 54.8\%. DeepMath OPSD uses 8\% fewer FLOPs than \method and
reaches 56.3\%, excluding the cost of preparing the external DeepMath
data from its compute total. G-Zero has the lowest total cost,
$7.5\times10^{18}$ FLOPs, or 63\% of the \method budget, and reaches 55.8\%.
  \end{minipage}\hfill
  \begin{minipage}[c]{.53\linewidth}
    \includegraphics[width=\linewidth]{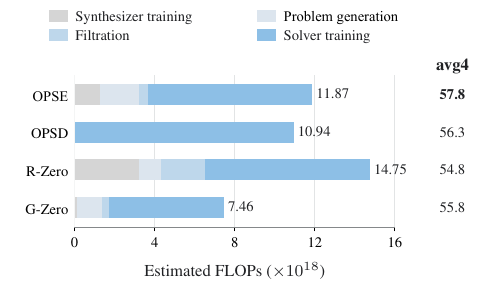}
  \end{minipage}
  \caption{\textbf{Compute and accuracy at checkpoints matched as closely as
  possible by solver-training FLOPs.} Each bar shows estimated FLOPs by stage and the total in units of
$10^{18}$. The right column gives four-benchmark mean accuracy (\%) at that
checkpoint.}
  \label{fig:stage_compute}
\end{figure}

Figure~\ref{fig:stage_compute} compares mean accuracy against total FLOPs,
including synthesizer training, problem generation, and filtering for
methods that produce their own data. We estimate generation and scoring
at $2P$ FLOPs per token and training at $6P$, where $P$ is the number of
model parameters. We select one checkpoint per method to match cumulative
solver-training FLOPs as closely as the available checkpoints allow.
Table~\ref{tab:main_math_results} selects checkpoints by AMC23 accuracy,
so the two comparisons can report different accuracies.

\section{Limits of Final-Answer Reweighting}
\label{app:consensus_kl}

In \method, the majority answer and its vote share help decide which hints earn a reward during
synthesis. At distillation time the student receives the hinted teacher's
token predictions. Could reweighting responses by their final answers alone
reproduce this teacher? Fix a problem and let $P$ and $Q$ be the unhinted
and hinted distributions on the same finite set of responses, with positive
probability throughout. Write $A=\ans(Y)$ for the final answer. For any
positive weights $w$, let $P_w(y)=P(y)w(\ans(y))/\mathbb E_P[w(A)]$.
This family includes the unrestricted optimizer of
$\mathbb E_R[r(A)]-\beta\KL(R\|P)$ for a fixed majority-vote reward
as in TTRL or R-Zero: $w(a)=\exp(r(a)/\beta)$ for $\beta>0$.

\begin{proposition}[Best approximation by final-answer reweighting]
\label{prop:answer_reweight}
Writing $P_A,Q_A$ for the answer marginals, we have
\begin{equation}
  \min_{w>0}\KL(Q\|P_w)
  = \sum_a Q_A(a)\,\KL\!\left(Q(Y\mid A=a)\,\|\,P(Y\mid A=a)\right).
  \label{eq:within_answer_kl}
\end{equation}
\end{proposition}
\begin{proof}
Reweighting multiplies all responses with answer $a$ by the same factor,
so $P_w(Y\mid A=a)=P(Y\mid A=a)$. By the KL chain rule, $\KL(Q\|P_w)$
equals the displayed sum plus $\KL(Q_A\|(P_w)_A)$. Choosing
$w(a)=Q_A(a)/P_A(a)$ makes the latter term zero.
\end{proof}

For example, two responses to the trail problem in Appendix~\ref{app:trail_case_study}
might both answer six, but only one might construct a network that attains six.
An answer reward multiplies their probabilities by the same factor. If the
hint shifts their relative odds, no choice of $w$ reproduces that shift.
The majority answer's vote share alone cannot tell us whether
such a shift occurred.

\end{document}